\documentclass[10pt]{article}

\newif\ifrunwayfonts     \runwayfontsfalse
\newif\ifrunwaysansbody  \runwaysansbodyfalse
\newif\ifrunwayaccent    \runwayaccentfalse
\newif\ifrunwaycover     \runwaycoverfalse
\newif\ifrunwaytoc       \runwaytoctrue
\newif\ifrunwaybackpage  \runwaybackpagetrue
\usepackage[margin=1in]{geometry}
\usepackage{amsmath,amssymb}
\usepackage{runway}
\usepackage{graphicx}
\usepackage{placeins}
\usepackage{booktabs}
\usepackage{tabularx}
\usepackage{multirow}
\usepackage{xcolor}
\usepackage{microtype}
\usepackage{tikz}
\usetikzlibrary{arrows.meta,positioning,calc}
\usepackage[numbers,sort&compress]{natbib}

\definecolor{pxblue}{HTML}{2A78D6}
\definecolor{pxorange}{HTML}{EB6834}
\definecolor{pxaqua}{HTML}{1BAF7A}
\definecolor{pxink}{HTML}{0C0C0C}
\definecolor{pxsec}{HTML}{404040}
\definecolor{pxmuted}{HTML}{7C7C7C}
\definecolor{pxaxis}{HTML}{C4C4C4}
\definecolor{pxhair}{HTML}{E4E5E6}
\definecolor{pxneutral}{HTML}{EFEFEF}

\usepackage{hyperref}

\newcommand{\praxis}{Praxis-1}
\newcommand{\cm}{\ensuremath{\,\mathrm{cm}}}
\newcommand{\ms}{\ensuremath{\,\mathrm{ms}}}
\newcommand{\hhN}{100}
\newcommand{\hhPraxis}{88}
\newcommand{\hhFlux}{80}
\newcommand{\hhPraxisCI}{80.2, 93.0}
\newcommand{\hhFluxCI}{71.1, 86.7}
\newcommand{\hhP}{0.18}
\newcommand{\hhSessionN}{50}
\newcommand{\hhAMPraxis}{41}
\newcommand{\hhAMFlux}{42}
\newcommand{\hhPMPraxis}{47}
\newcommand{\hhPMFlux}{38}
\newcommand{\rrNovN}{60}
\newcommand{\rrNovPraxis}{37}
\newcommand{\rrNovPraxisAlt}{37}
\newcommand{\rrNovFlux}{38}
\newcommand{\rrNovCosmos}{45}
\newcommand{\rrNovDreamZero}{29}
\newcommand{\rrNovPi}{1}

\title{\praxis: From Video Pretraining to Robot Control}
\runwaysubtitle{Technical report}
\runwayshorttitle{\praxis{} technical report}

\author{Aarush~Gupta, Anastasis~Germanidis, Andy~Chen, Anton~Pankratov, \'{A}ron~Filkey,
  Baptiste~Bellot-Gurlet, Cindy~Wang, Cole~Garry, Daniel~Mendelevitch, Ethan~Rosenthal,
  Georgy~Savva, Hui~Zhang, Jill~Couser, Jimei~Yang, Kyra~Mozley, Lucas~Kabela,
  Omar~El~Khalifi, Oscar~Fossey, Pablo~Pern\'{\i}as, Pedro~Gengo, Piero~Esposito, Rik~Heijdens,
  Tarek~Ayed, Thomas~Rossi, Wei~Zhang, Yassine~Tahi, Ziyi~Tang}
\runwayaffiliation{Runway}
\date{December 2, 2026}

\begin{document}
\maketitle

\begin{abstract}
\praxis{} is a visuomotor policy built on a 27B-parameter mixture-of-experts video foundation
model. A small action expert reads the video backbone while both denoise the next chunk of
video and actions, so the actions are conditioned on the future the model imagines. To locate
the remaining error, we compare actions read off the true future with actions read off the
imagined one on held-out DROID windows. The error is about five times larger with the imagined
future, so most of it comes from predicting the future, not from turning it into actions, which
points to better video prediction as the source of the next gains. Fine-tunes from later
checkpoints of one mid-training run tend to score higher in closed-loop simulation, on a robot
seen in mid-training and on one never seen. For the DROID and YAM checkpoints, two joint
denoising steps are enough for real-time control on a single GPU. Fine-tuned on DROID, \praxis{}
is the top world action model and the top open-source robot foundation model on NVIDIA's
RoboLab-120 leaderboard at the time we published the weights, and it adapts to new robots with
a short fine-tune. We release four checkpoints and the code to run, serve, simulate and
fine-tune them under the Apache 2.0 license.
\end{abstract}

\runwaytableofcontents
\section{Introduction}
\label{sec:intro}

A robot that performs tasks on a table has to know what the objects are, how they move when pushed,
grasped or dropped, and what the scene will look like a second from now. Most of this
knowledge is not specific to robots. It is captured in the billions of hours of video of people and
things in the physical world available on the web. In contrast, robot demonstrations are expensive. The largest
open collections hold thousands to tens of thousands of hours~\citep{droid,openx,abc}.

Vision-language-action models (VLAs) bring web knowledge to robots through a pretrained
vision-language backbone~\citep{openvla,pi0,pi05,gr00tn1}. Such a backbone knows what is in
an image, but it was never trained to predict future frames. Video generation models are
trained on exactly that. A growing line of work therefore builds policies on video models.
Some generate a video plan and then infer the actions~\citep{unipi}. Others
read actions from video features~\citep{videopolicy,vpp,mimicvideo}, or denoise video and actions
jointly~\citep{uva,uwm,dreamzero,motubrain,motus2,cosmospolicy,gr00t2}. These \emph{world action
models} raise three design questions. This report answers them for one large model:
\begin{enumerate}
  \item \textbf{How should actions enter a video model without damaging it?}
  \item \textbf{What should the video model be trained on before it learns to act?}
  \item \textbf{Where does the remaining error come from, and so where should the next unit
        of compute go?}
\end{enumerate}

\paragraph{\praxis.}
\praxis{} is our answer (Figure~\ref{fig:arch}). It builds on a 27B-parameter
mixture-of-experts video foundation model with 2.8B parameters active per token, pretrained
with full-sequence attention (Section~\ref{sec:base}). A policy has to act before the future
exists, so our first mid-training stage converts this video backbone into a
\emph{chunk-causal} world model~\citep{dreamzero}, in which each short chunk of time is denoised given clean
copies of the chunks before it (Section~\ref{sec:cc}). On top of it, \praxis{} adds a separate
314M-parameter action expert. Our design rule is \emph{decouple to preserve, couple to act}:
the video backbone never takes action or proprioception tokens as input, so it remains a video model
and the actions are read from the future it imagines (the action loss still trains the backbone); the expert reads eight depths of the
backbone while both denoise the same chunk, so its actions are conditioned on the imagined
future; and one set of chunk-causal masks serves both training and inference
(Section~\ref{sec:arch}).

\paragraph{Training on embodied video.}
After large-scale video pretraining, we train \praxis{} in three more stages
(Section~\ref{sec:training}). \emph{Embodied-video} mid-training uses robot, egocentric-human
and general video. An action stage attaches the expert and trains it across many robots
while the backbone keeps its video objective. A short fine-tune per robot follows. Egocentric
human video is the largest part of the mix of the released mid-trained base checkpoint,
about 48\% of the tokens, with robot video at 37\% and general video at
14\%.

\paragraph{Video prediction is the bottleneck.}
The central empirical finding of this report is a decomposition of action error
(Sections~\ref{sec:eval} and~\ref{sec:offline}). Following mimic-video~\citep{mimicvideo},
we read actions off the true future video (the \emph{oracle}) and off the model's own
imagined video (\emph{deployment}). Our metric is the mean distance between the predicted
and the recorded end-effector position at the end of each 1.6-s chunk, over the second to fourth
chunks of 32 held-out DROID windows. These three chunks follow recorded video; the first chunk
starts from a single frame and is left out.
\begin{itemize}
  \item \textbf{Oracle.} Given the true future video, this error is {1.14\cm} for
        the released single-arm checkpoint, and it trends down with more mid-training.
  \item \textbf{Deployment.} With its own imagined video, the error is {5.71\cm},
        and it levels off near this value across mid-training checkpoints.
  \item \textbf{The gap.} In earlier fine-tunes, letting the expert re-read the video it
        sampled added less than {0.15\cm}, so the gap comes from \emph{which future} the
        video model samples, not from reading actions off it.
\end{itemize}
The ground truth is a teleoperated demonstration, so these offline errors are a proxy.
What matters on a robot is task success and the rate at which tasks are completed, which we
measure in simulation and on real robots (Section~\ref{sec:results}). A controlled scaling
study points the same way. On a 20B dense predecessor of our backbone, oracle error falls
steadily as the video model is pretrained on more hours of general video, for general video
alone from {7.49\cm} at 10 hours to {3.69\cm} at 100k hours
(Section~\ref{sec:offscale}). In closed-loop simulation, fine-tunes from later checkpoints of one
mid-training run tend to score higher, on a robot seen in mid-training and on one never seen,
though not at every step (Section~\ref{sec:scaling}). Together these results suggest that, for world action models, the next gains in action
accuracy will come from better video prediction.

\paragraph{Fast enough to act.}
At serving time we find that two joint denoising steps are sufficient for the DROID and YAM
checkpoints: in simulation they scored at least as high as 4, 8 and 20 steps (Section~\ref{sec:serving} discusses why), and they keep
each call short. On one H100 a call returns 1.6\,s of motion in
0.14--0.18\,s round trip. By default the client streams each observation as it is
sampled, so the server encodes the history and starts the backbone's work before the call. With real-time
chunking (RTC)~\citep{rtc} a call takes as long, and the robot keeps executing while it runs,
so it never stops to wait (Section~\ref{sec:serving}).

\paragraph{Results.}
\praxis{} fine-tuned on DROID is the top world action model and the top open-source robot
foundation model on NVIDIA's RoboLab-120 leaderboard~\citep{robolab} at the time we published the weights (555 of
1,200 episodes under the official protocol). The entries above it are agents that drive a
frontier model and closed models (Table~\ref{tab:main}). On a real Franka arm it achieves a
competitive success rate against FLUX~3 Action~\citep{flux3action}, which Black Forest Labs
reported in September 2026 as a new RoboLab-120 state of the art, with \hhPraxis{}
of \hhN{} episodes against \hhFlux{} on that model's published tasks. \praxis{}
can adapt to various embodiments, from single arms to bimanual robots and mobile
manipulators.
Adapted to a bimanual YAM robot, it handles everyday tasks such as placing a mug upside down
on a tray, putting an item in a box and closing the lid, and clearing bottles into a bin. On
the same station, over 30 episodes per system, it finishes tasks about
16$\times$ faster than a frontier LLM agent driving the robot directly, at about
1/60 of the cost per completed task (Section~\ref{sec:astra}).
It also adapts quickly to new robots.
Two were absent from all earlier stages. From 29 minutes of data it learns a new
robot's task in simulation. Fine-tuned on RT-1's data~\citep{rt1}, it reaches 80.0\%
on SimplerEnv, against 39.7\% for FLUX~3 Action fine-tuned on the same data
(Section~\ref{sec:posttrain}). A fine-tune also runs the low-cost SO-101 arm, a robot already
in the mid-training data, from new camera views (Section~\ref{sec:so101}).

\paragraph{Contributions.}
Chunk-causal adaptation of a video model~\citep{diffusionforcing,causvid} and embodied
mid-training~\citep{flux3action} follow prior work. Our contributions are:
\begin{enumerate}
  \item \textbf{A world action architecture on a large sparse video backbone}
                (Section~\ref{sec:arch}), inspired by DeVA~\citep{deva} and DDT~\citep{ddt}: the
        action expert is a second decoder on the backbone's encoder that reads eight encoder
        depths while both denoise the same future chunk, with chunk-causal masks~\citep{dreamzero}
        and per-embodiment projections so that one expert drives single-arm and bimanual
        robots; and the ablations that shaped it (Section~\ref{sec:ablations}).
  \item \textbf{Mid-training compute scaling} (Section~\ref{sec:scaling}). Fine-tunes from
        later checkpoints of one mid-training run tend to score higher in closed-loop simulation, on a robot seen
        in mid-training (RoboLab-120) and on one never seen (SimplerEnv). Offline, oracle error
        falls steadily with hours of pretraining video, for general video alone up to 100k
        hours (Section~\ref{sec:offscale}).
  \item \textbf{An oracle-versus-deployment analysis} of the released checkpoint, following
        mimic-video~\citep{mimicvideo}. Video prediction, not the action readout, limits
        deployment accuracy (Section~\ref{sec:offline}).
  \item \textbf{Post-training on five embodiments} (Sections~\ref{sec:posttrain}
        and~\ref{sec:results}): a single-arm Franka on DROID, a bimanual YAM station, two
        robots absent from all earlier stages (Noble Machines' robot and the Google robot of
        RT-1), and the low-cost SO-101 arm (already in the mid-training data). We report the
        recipe choices that mattered and compare with a frontier LLM agent on the same station.
  \item \textbf{Training throughput} (Section~\ref{sec:systems}): the optimizations that
        raised the utilization of the chunk-causal mid-training run from 10.5\%
        to 17.8\% MFU.
  \item \textbf{Fast serving} (Section~\ref{sec:serving}): two-step joint sampling and
        real-time chunking with a junction rule that removes the oscillation of the naive
        crossfade.
  \item \textbf{An open release}: four checkpoints (fine-tuned on DROID, on a bimanual YAM
        robot and on the SO-101 arm, and the mid-trained base) and NVFP4 versions of the three
        fine-tunes, with inference, serving, simulation
        and fine-tuning code, under the Apache 2.0 license, at
        \url{https://github.com/runwayml/praxis-1-oss} (Section~\ref{sec:conclusion}).
\end{enumerate}

\section{The \praxis{} model}
\label{sec:arch}

\begin{figure}[t]
  \centering
  \begin{tikzpicture}[
    font=\sffamily\sansmath\scriptsize, text=pxsec,
    >={Stealth[length=3.5pt,width=3pt]},
    blk/.style={draw=pxblue, line width=0.4pt, minimum width=0.36cm,
      minimum height=0.80cm, inner sep=0pt},
    xl/.style={draw=pxaqua, line width=0.4pt, minimum width=0.31cm,
      minimum height=0.80cm, inner sep=0pt},
    io/.style={draw=pxaxis, line width=0.4pt, rounded corners=2pt, align=center,
      inner sep=2.5pt, fill=white, text=pxink},
    flow/.style={->, line width=0.5pt, draw=pxsec},
    tiny/.style={font=\sffamily\sansmath\tiny},
  ]
  \def\ex{3.85}
  \def\ep{0.47}
  \def\dx{11.05}
  \foreach \i in {0,...,13} {
    \ifnum\i<2 \def\f{white}\else\def\f{pxblue!22}\fi
    \node[blk, fill=\f] (e\i) at ({\ex+\ep*\i}, 0) {};
    \node[tiny, text=pxsec] at ($(e\i.south)+(0,0.13)$) {\i};
  }
  \foreach \i in {0,...,5} {
    \ifnum\i<1 \def\f{white}\else\def\f{pxblue!22}\fi
    \node[blk, fill=\f] (d\i) at ({\dx+\ep*\i}, 0) {};
  }
  \foreach \j in {0,...,15} {
    \ifodd\j \def\f{pxaqua!14}\else\def\f{pxaqua!55}\fi
    \node[xl, fill=\f] (x\j) at ({\ex+13*\ep/15*\j}, -2.25) {};
  }
  \foreach \b/\x in {0/0,2/2,4/4,6/6,7/8,9/10,11/12,13/14} {
    \fill[pxblue] (e\b.south) circle (1.1pt);
    \draw[flow, draw=pxblue!80!black] (e\b.south) -- (x\x.north);
  }
  \draw[flow] (e13.east) -- node[above, align=center, tiny, yshift=1pt]
    {per-token\\modulation} (d0.west);

  \node[io] (txt) at (1.55, 0.55) {instruction $\to$ Qwen3.5-2B\\[-1pt]{\color{pxsec}(frozen)}};
  \node[io] (vae) at (1.55, -0.55) {camera canvas $\to$ Wan2.2 VAE\\[-1pt]{\color{pxsec}(frozen)}};
  \coordinate (ein) at ($(e0.west)+(-0.3,0)$);
  \draw[line width=0.5pt, draw=pxsec] (txt.east) -| (ein);
  \draw[line width=0.5pt, draw=pxsec] (vae.east) -| (ein);
  \draw[flow] (ein) -- (e0.west);
  \node[io] (xin) at (1.55, -2.25) {noised actions $a_k$, pose $P_k$,\\[-1pt]8 future tokens};
  \draw[flow, draw=pxaqua!70!black] (xin.east) -- (x0.west);
  \node[tiny, align=left, anchor=west, text=pxsec] at (0.0, -1.42)
    {\textcolor{pxblue}{$\bullet$}\,8 taps: encoder blocks 0, 2, 4, 6, 7, 9, 11, 13.\\
    No action or pose token enters the backbone;\\the action loss trains it through the taps.};

  \node[text=pxink, anchor=south west, inner sep=1pt] (nk) at ($(d0.north west)+(0,0.42)$)
    {\textcolor{pxorange}{$\blacksquare$}\ noised chunk $n_k$};
  \draw[flow, draw=pxorange] (nk.south -| d0) -- (d0.north);

  \node[io, anchor=west] (vout) at ($(d5.east)+(0.3,0)$) {video\\[-1pt]velocity $v^{\mathrm{v}}_k$};
  \draw[flow] (d5.east) -- (vout.west);
  \node[io, anchor=west] (aout) at ($(x15.east)+(0.3,0)$)
    {action velocity $v^{\mathrm{a}}_k$: 6 tokens = 24 rows};
  \draw[flow] (x15.east) -- (aout.west);

  \node[anchor=south west, align=left, inner sep=0pt, text=pxink] at ($(e0.north west)+(0,0.12)$)
    {\textbf{Backbone encoder} (DDT condition encoder)\\[-0.5pt]{\color{pxsec}14 blocks on
    2$\times$2 latent patches; reads $G$, $c_{<k}$ and $n_k$}};
  \node[anchor=north west, align=left, inner sep=0pt, text=pxink] at ($(d0.south west)+(0,-0.12)$)
    {\textbf{Backbone decoder} (DDT velocity decoder)\\[-0.5pt]{\color{pxsec}6 blocks; full
    latent grid; noised only}};
  \node[anchor=north west, align=left, inner sep=0pt, text=pxink] at ($(x0.south west)+(0,-0.12)$)
    {\textbf{Action expert} (314M): {\color{pxsec}16 layers; cross-attention into one tap
    \textcolor{pxaqua!55}{$\blacksquare$} alternates with self-attention
    \textcolor{pxaqua!14}{$\blacksquare$}}};
\end{tikzpicture}

  \caption{\praxis{} predicts the next chunk of video and the next chunk of actions from one
  shared representation. The backbone is a DDT-style encoder--decoder~\citep{ddt} (white:
  dense blocks; blue: MoE blocks). Its encoder reads the global tokens $G$ (registers,
  instruction, anchor frame), the clean history $c_{<k}$ and the noised chunk $n_k$; its
  decoder denoises the video of $n_k$ under the encoder's output. The action expert is a
  second decoder on the same encoder: each of its eight cross-attention layers reads one
  encoder tap together with $G$. The action expert reads the backbone; the backbone never reads
  actions.}
  \label{fig:arch}
\end{figure}
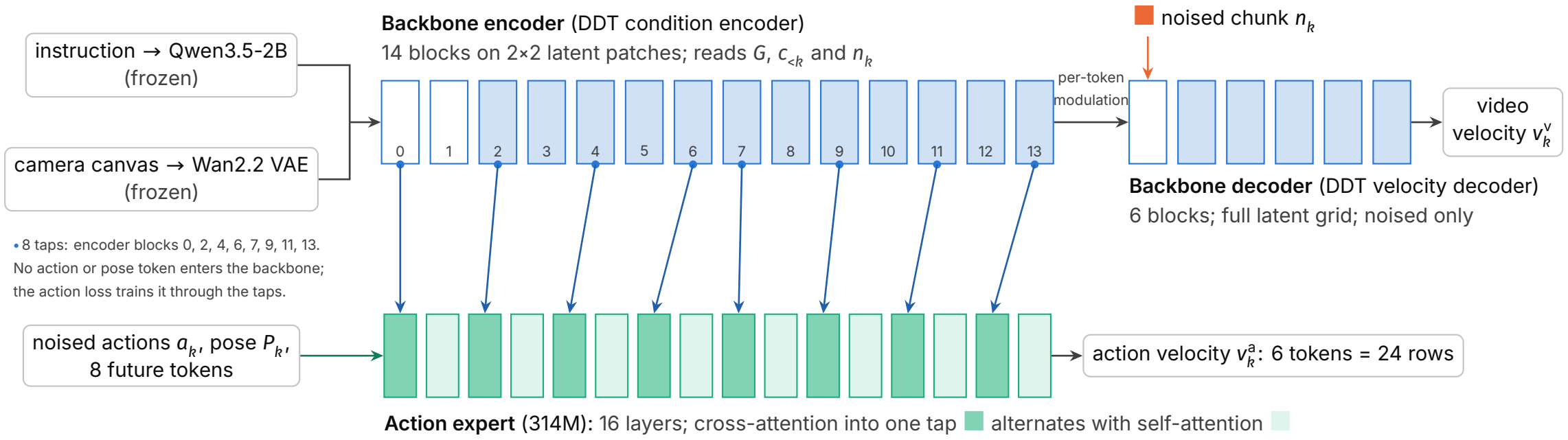

\praxis{} is a \emph{world action model}. Given an instruction, a short history of camera
frames and the robot's pose, it predicts the next chunk of video (what the cameras will see)
and the next chunk of actions (where the end-effector and gripper should go).
Both are denoised together with flow matching. At deployment the video is always denoised,
because the actions are read from it, but it is decoded to pixels only when we want to look
at it. The model has three parts (Figure~\ref{fig:arch}):
\begin{enumerate}
  \item the video backbone of Section~\ref{sec:base}, a DDT-style condition encoder and
        velocity decoder~\citep{ddt}, converted to chunk-causal attention
        (Section~\ref{sec:cc});
  \item a separate action expert that reads the backbone's encoder through cross-attention
        (Section~\ref{sec:expert});
  \item thin per-embodiment input and output projections (Section~\ref{sec:actions}).
\end{enumerate}
One set of attention rules ties them together (Section~\ref{sec:masks}).

\subsection{The video backbone}
\label{sec:base}

\praxis{} is built on a video foundation model, a diffusion transformer pretrained to
generate images, video and audio from text and from reference images, clips or sounds.
Such a model is a natural base for a world action model for three reasons. First, to
generate plausible clips it must represent objects, contacts, and camera and body motion.
It learns this from far more video than any robot dataset holds; our mid-training has
about 10k hours of robot video with actions (Section~\ref{sec:data}).
Second, the action expert predicts actions from the video model's intermediate features
(Section~\ref{sec:expert}), so the actions can only be as good as the future those features
encode. The oracle analysis of Section~\ref{sec:offline} shows that most of the remaining
action error comes from video prediction. Third, it is cheap per token. The sparse backbone
activates 2.8B of its 27B parameters, and a high-compression latent space keeps sequences
short, which matters for real-time control (Section~\ref{sec:serving}). Its
reference-conditioned tasks are close to next-shot prediction, but it was not pretrained to
roll one clip forward chunk by chunk. The first mid-training stage teaches this
(Section~\ref{sec:cc}).

\paragraph{Backbone architecture.} The backbone is a diffusion transformer split into a
condition encoder and a velocity decoder, as in DDT~\citep{ddt}. It operates in the latent
space of the frozen Wan2.2 VAE~\citep{wan,wan22} (4$\times$ in time, 16$\times$16 in space,
48 channels) and reads the caption through a frozen Qwen3.5-2B text
encoder~\citep{qwen35}. The encoder (14 blocks) reads the whole sequence on 2$\times$2
latent patches. The decoder (6 blocks) holds only the noised targets on the full latent grid
and is modulated token by token by the encoder's output, so most of the depth runs on a
quarter of the tokens. Seventeen of the 20 feed-forward layers are mixture-of-experts
layers that follow DeepSeek-V3~%
\citep{deepseekv3}, with one shared and 128 fine-grained routed experts, 8 routed per token,
a sigmoid router, bias-based balancing that needs no auxiliary loss~\citep{auxfreelb} and a
small sequence-level auxiliary loss. The backbone has 26.9B parameters,
2.8B active per token. It was pretrained with rectified
flow~\citep{rectifiedflow} and full bidirectional attention within each clip, at a pixel
area of at most 256$\times$256, and at 24 frames per second. Appendix~\ref{app:base} gives the
full architecture (Table~\ref{tab:base}) and the pretraining tasks and data.

\subsection{From full attention to a chunk-causal world model}
\label{sec:cc}

The base model is pretrained with full-sequence attention, in which every frame of a clip
attends to every other frame, including later ones. A policy cannot do that. When it acts,
the future does not exist yet, and it must be able to extend a rollout one step at a time. The first
stage of our mid-training therefore converts the backbone into a \emph{chunk-causal} model.

\paragraph{Conversion.}
We split each clip into chunks of a few latent frames.\footnote{In \praxis{} a chunk is 6
latent frames, i.e.\ 24 video frames or action rows at 15\,Hz (the first chunk of a window
is shorter).}
We then make four changes to how the backbone is trained:
\begin{enumerate}
  \item \textbf{Teacher forcing with clean copies.} The sequence carries a noised version
        of every chunk and a clean ($t=0$) copy of each earlier chunk. Each noised chunk is
        trained to denoise itself given the clean copies of the chunks before it.
  \item \textbf{A block-causal mask} (Section~\ref{sec:masks}). Noised chunk $k$ sees the
        clean chunks $<k$ and itself, never its own clean copy and never another noised
        chunk. Clean chunks see only earlier and current clean chunks.
  \item \textbf{One noise level per chunk}, drawn independently as in Diffusion Forcing~%
        \citep{diffusionforcing}. The timestep modulation is applied per chunk.
  \item \textbf{Positional encoding} in which a clean copy and its noised twin, which cover
        the same wall-clock time, get the same positions.
\end{enumerate}
The conversion starts from the pretrained weights and is continued training, mid-training stage 1a. We
first train, without actions, on the base model's own pretraining task mix (on concept-balanced
data) with the new structure, and only then switch to embodied video (Section~\ref{sec:stages}).

\paragraph{Benefits.}
\begin{itemize}
  \item \textbf{Training equals serving.} Closed-loop control unrolls exactly the training
        mask. The committed chunks are the clean context and the next chunk is the noised
        one, so the attention pattern does not change between training and test.
  \item \textbf{Every context depth in one pass.} A window of $K$ chunks trains the model,
        in one forward pass, to predict chunk 1 from the first frame alone, chunk 2 from one
        chunk of history, and so on. With $K=4$ this gives four supervised chunks per
        sample, as in language-model training.
  \item \textbf{Committed context can be computed ahead.} Clean chunks never attend to
        later chunks, so their representation does not depend on what comes next, and the
        backbone's work on the observed history can run while the robot is still executing.
\end{itemize}

\paragraph{Costs.}
\begin{itemize}
  \item \textbf{Sequence length.} The clean copies roughly double the video tokens of a
        window. At about 12.4k backbone tokens per sample, attention is about
        60\% of the backbone's FLOPs under dense pricing (the executed block-sparse mask attends fewer pairs). The block-sparse mask also makes high
        utilization harder to maintain.
  \item \textbf{History from the policy's own actions.} The attention pattern and the kind
        of context are the same in training and at deployment: clean, observed frames, never
        generated ones. What differs is where the history comes from: in training it is a
        recorded demonstration, and at deployment it is what the robot observed after its own
        actions, which can drift away from the demonstrations. Our offline analysis
        (Section~\ref{sec:offline}) conditions on recorded history, so it does not measure this
        effect; only closed-loop evaluation includes it.
\end{itemize}

\subsection{The action expert}
\label{sec:expert}

The action expert turns what the backbone imagines into motor commands. It reads the
backbone's features of the observed history and of the chunk being denoised, and predicts that
chunk's actions. It is the only part of the model that sees actions or the robot's pose, so
the backbone can stay a video model. The design is closest in spirit to DeVA~\citep{deva}, which also
keeps a separate action expert that reads several depths of the video model. The expert is a
dense transformer of 16 layers that alternate between cross-attention into the backbone and
self-attention among its own tokens. It has width 1024, 16 heads of 64 dimensions and GEGLU
feed-forward layers, and 314M parameters, 302M of them in the 16
blocks.

\paragraph{Tokens.}
For each chunk $k$ the expert holds three kinds of query token:
\begin{itemize}
  \item one \emph{boundary-pose} token $P_k$ carrying the robot's pose at the start of the
        chunk;
  \item 8 learned \emph{future} tokens $F_{k,1..8}$;
  \item 6 \emph{action} tokens $A_{k,1..6}$, each packing 4 consecutive action rows.
\end{itemize}
The flow-matching time of the chunk's actions enters at the input and through a scale-only
adaptive RMS norm (AdaLN) before the attention and the feed-forward layer of every block.

\paragraph{Reading the backbone through taps.}
The $\ell$-th cross-attention layer reads the output of backbone encoder block $b(\ell)$, with
$b = (0, 2, 4, 6, 7, 9, 11, 13)$. These eight depths are spread evenly over the 14 encoder
blocks and end at the last one. The tap features are RMS-normalized, scaled by one learned
vector and projected from 3072 to 1024 dimensions, with the scale and projection shared by
all taps:
\begin{equation}
  \mathrm{KV}_\ell = \big[\, W_{\mathrm{g}}\, G \,;\; W_{\mathrm{tap}}\big(\gamma \odot
  \mathrm{RMSNorm}(z_{b(\ell)})\big) \big],
\end{equation}
where $z_b$ are the frame tokens at block $b$, $G$ are the global tokens (registers,
instruction and anchor frame, i.e.\ the first frame of the window, encoded on its own as a one-frame latent) and $W_{\mathrm{g}}$ is a separate 3072-to-1024 projection
for them. The global tokens are taken from the input of the first block rather than from
deep layers, because deep backbone states carry massive-activation ``sink'' tokens. Each
cross-attention layer reads a different depth.

\paragraph{A second decoder on the DDT encoder.}
As in DDT~\citep{ddt}, the encoder turns the noisy input into a condition and the video
decoder predicts the velocity under it, conditioned on the encoder's last block. The action
expert is a second, much smaller decoder on the same encoder. It reads
eight encoder depths through cross-attention instead of one through modulation, and predicts
the velocity of the actions. Both decoders read the same encoder pass and denoise the same
chunk, and neither reads the other. At inference they share the flow timestep; in training their
timesteps are drawn independently (Section~\ref{sec:objective}). We tap only the encoder for
three reasons. First, DDT~\citep{ddt} dedicates the encoder to semantic extraction and the
decoder to predicting the velocity.
Second, reading the decoder would require running it, at four times as many tokens per frame,
before every action prediction. Reading only the encoder instead lets the server skip the last
video-decoder pass (Section~\ref{sec:serving}). Third, the deepest tap (block 13) is the
encoder output that the video decoder itself is conditioned on. These are design choices; we
did not ablate the tap set.

\paragraph{Conditioning on the noised chunk.}
The expert's chunk-$k$ queries see the clean backbone frames strictly before chunk $k$
\emph{and the noised backbone frames of chunk $k$ itself}, i.e.\ the video being denoised at
the same time as the actions. This makes \praxis{} a world action model rather than a
policy on observations: the actions are conditioned on the future the backbone is imagining.
The consequence is that the taps change at every denoising step, so the expert's
cross-attention keys cannot be cached across steps. A clean-only variant (no noised frames) would be cacheable
but would drop the imagined future. The closest measurement is at inference. Running the
backbone once and then 2 denoising steps of the expert alone scored 28.5\% on
RoboLab-120, against 39.3\% for 2 joint steps (Table~\ref{tab:ablations}).

\paragraph{Gradients and initialization.}
Actions and proprioception never enter the backbone, so the expert is the only action path.
The action loss still trains the backbone through the taps. The output head is initialized
from a normal distribution with standard deviation $10^{-3}$ rather than zero, so that every
expert parameter receives a gradient from the first step (Appendix~\ref{app:arch}).

\subsection{Attention masks}
\label{sec:masks}

\begin{figure}[t]
  \centering
  \includegraphics{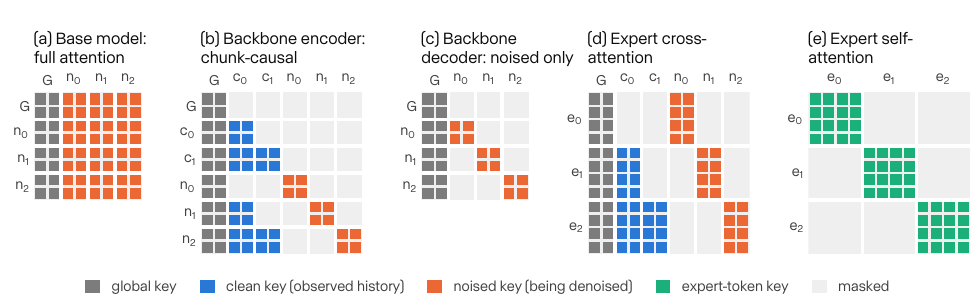}
  \caption{One rule set, four masks, against the base model's full attention. Each panel
  is evaluated with the released mask builders on a small window of 3 chunks (2 latent frames
  per chunk, one token per frame; real sizes in Table~\ref{tab:arch}). Rows are queries,
  columns keys. $G$: global tokens; $c_j$: clean copy of chunk $j$; $n_k$: noised chunk
  $k$; $e_k$: the expert's tokens of chunk $k$ (pose, future and action tokens). In
  (b)--(e), every token may read the global tokens, the global tokens read only each
  other and nothing reads the future.}
  \label{fig:masks}
\end{figure}

Four rules define every mask in the model (Figure~\ref{fig:masks}).
\begin{enumerate}
  \item \textbf{Global tokens} (registers, instruction, anchor frame) are visible to every
        token, and attend \emph{only to each other}. They also serve as attention sinks. If they could read clean chunks, the
        ground truth of a later chunk could reach an earlier noised chunk in two hops
        through them.
  \item \textbf{Backbone encoder.} Clean chunk $j$ reads the clean chunks $\le j$
        (bidirectionally within its own chunk). Noised chunk $k$ reads the clean chunks
        $<k$ and its own noised tokens. It never reads any other noised chunk, nor its own
        clean copy, which would let it copy the answer. The last chunk's clean copy is read
        by no token and is dropped.
  \item \textbf{Backbone decoder.} The decoder holds only the noised chunks, and each reads
        only itself and the registers. History reaches it through the encoder's attention.
        Each noised token is modulated by its own encoder output, which has already attended
        to the earlier chunks.
  \item \textbf{Action expert.} Cross-attention follows the backbone's rule for chunk $k$
        and reads the globals, the clean frames before $k$ and the noised frames of $k$.
        Self-attention is strictly block-diagonal per chunk. Each chunk has its own
        boundary-pose token. A single pose token shared by all chunks would need the
        permissions of the last chunk, and the actions of earlier chunks could then see the
        video of later ones.
\end{enumerate}

\subsection{Actions, embodiments and inputs}
\label{sec:actions}

\paragraph{Relative per-chunk actions.}
An action row is the command for one control step, a target end-effector pose and a gripper
command. Position and rotation are expressed \emph{relative to the robot's pose at the start
of the chunk}, with rotation in the continuous 6-D representation. The gripper is absolute. A
single-arm row has 10 dimensions; a bimanual row concatenates two arms (20 dimensions). The
position and gripper dimensions are mapped from their 1st--99th percentile range to $[-1, 1]$
and clipped. The 6-D rotation is already bounded and is left unchanged. The expert thus
predicts small, well-scaled increments, and the absolute pose enters only through the
boundary-pose token.

\paragraph{Embodiments.}
The expert's weights are shared across embodiments. Each embodiment has its own action-in,
pose-in and action-out projections. During mid-training several robots also train on joint
positions for half of their windows.

\paragraph{Inputs.}
\begin{itemize}
  \item \textbf{Cameras.} All views are tiled side by side on one canvas. Each view is
        resized to a fixed tile with its aspect ratio kept; where the shapes differ, the few extra
        rows or columns are trimmed equally from both sides, and nothing is padded.
  \item \textbf{Pose.} The pose at the start of each chunk is standardized per dimension.
        It is dropped for a whole sample 10\% of the time.
    \item \textbf{Text.} 10\% of robot samples are trained with an empty instruction, which
        allows text-only classifier-free guidance at inference (Section~\ref{sec:serving}).
\end{itemize}

\subsection{Objective}
\label{sec:objective}

Both streams use rectified flow~\citep{rectifiedflow,flowmatching}. For a clean sample
$x_0$ (video latents or normalized actions of one chunk), noise $\epsilon \sim
\mathcal{N}(0, I)$ and time $t \in [0,1]$,
\begin{equation}
  x_t = (1-t)\,x_0 + t\,\epsilon, \qquad v^\star = \epsilon - x_0 .
\end{equation}
Each chunk $k$ draws its own video time $t^{v}_k$ and its own action time $t^{a}_k$:
\begin{equation}
  t^{v}_k \sim \mathrm{Shift}_5\!\big(\mathcal{U}(0,1)\big), \qquad
  t^{a}_k \sim \mathcal{U}(0,1), \qquad
  \mathrm{Shift}_s(u) = \frac{s\,u}{1 + (s-1)\,u}.
\end{equation}
The shifted video distribution puts more mass at high noise and follows DreamZero~%
\citep{dreamzero}. The two times are drawn \emph{independently}. If the action time were tied
to the video time, the expert could take a shortcut by reading actions off an almost-clean
video, which deployment never provides. The loss adds the video and action velocity errors
with equal weights. Each is a mean squared error over all noised chunks. The video error is
averaged over every latent element, and the action error over the action dimensions and then
over the action tokens. The small sequence-level balance loss of the mixture-of-experts
routers (Section~\ref{sec:base}) is added with weight $10^{-4}$:
\begin{equation}
  \mathcal{L} = \mathrm{MSE}\big(\hat v^{v}, v^{v\star}\big)
             + \mathrm{MSE}\big(\hat v^{a}, v^{a\star}\big)
             + 10^{-4}\,\mathcal{L}_{\mathrm{balance}} .
\end{equation}
The video loss is kept during fine-tuning. Everything except the text encoder and the
autoencoder is trainable.

\section{Training: stages, data and key ablations}
\label{sec:training}
\label{sec:midtrain}

\subsection{Stages}
\label{sec:stages}

\begin{figure}[t]
  \centering
  \begin{tikzpicture}[
    font=\sffamily\sansmath\scriptsize, text=pxsec,
    >={Stealth[length=3.5pt,width=3pt]},
    frame/.style={draw=pxaxis, line width=0.4pt, rounded corners=2pt, fill=white},
    ttl/.style={anchor=north west, inner sep=0pt, text=pxink, font=\sffamily\sansmath\scriptsize\bfseries},
    body/.style={anchor=north west, inner sep=0pt, text width=3.5cm, align=left,
      font=\sffamily\sansmath\scriptsize\linespread{0.95}\selectfont,
      execute at begin node={\hyphenpenalty=10000\exhyphenpenalty=10000}},
    bbn/.style={draw=pxblue, fill=pxblue!22, line width=0.4pt, minimum width=1.45cm,
      minimum height=0.32cm, inner sep=0pt, font=\sffamily\tiny, text=pxink, anchor=south west},
    expert/.style={draw=pxaqua, fill=pxaqua!40, line width=0.4pt, minimum width=0.7cm,
      minimum height=0.32cm, inner sep=0pt, font=\sffamily\tiny, text=pxink, anchor=west},
    head/.style={draw=pxaqua, fill=pxaqua!40, line width=0.4pt, minimum width=0.16cm,
      minimum height=0.16cm, inner sep=0pt, anchor=west},
    new/.style={font=\sffamily\tiny\bfseries, text=pxink, anchor=west, inner sep=1pt},
  ]
  \def\w{3.95}\def\bw{3.75}\def\bh{3.4}
  \foreach \k/\title/\body in {
    0/{0\enspace Video pretraining}/{Full-sequence attention. Data: the base-model mix.
      Targets: video.},
    1/{1\enspace Embodied video}/{(a) Convert to chunk-causal attention on the base task mix,
      with concept-balanced data. (b) Robot, egocentric, general and rendered interactive video at
      15\,fps. Targets: video.},
    2/{2\enspace Action mid-training}/{Embodied video (at the released base: egocentric
      48\%, robot 37\%, general 14\%), plus actions on robot
      windows and hand poses on egocentric ones. The expert's learning rate and its gradient
      into the backbone ramp up at the start of the stage.},
    3/{3\enspace Embodiment fine-tune}/{One robot, e.g.\ DROID. Targets: video and actions.
      Fresh per-robot projections; everything but the frozen encoders trains.}} {
    \draw[frame] ({\k*\w}, 0) rectangle ++(\bw, -\bh);
    \node[ttl] (t\k) at ({\k*\w+0.15}, -0.15) {\title};
    \node[body] at ({\k*\w+0.15}, -0.52) {\body};
    \node[bbn] (m\k) at ({\k*\w+0.15}, {-\bh+0.15}) {backbone};
  }
  \foreach \a in {0,1,2} {
    \draw[->, line width=0.5pt, draw=pxsec] ({\a*\w+\bw+0.03}, -0.25) -- ({(\a+1)*\w-0.03}, -0.25);
  }
  \node[expert] (x2) at ($(m2.east)+(0.12,0)$) {expert};
  \node[new] at ($(x2.east)+(0.04,0)$) {new};
  \node[expert] (x3) at ($(m3.east)+(0.12,0)$) {expert};
  \node[head] (h3) at ($(x3.east)+(0.08,0)$) {};
  \node[new] at ($(h3.east)+(0.03,0)$) {new heads};
\end{tikzpicture}

  \caption{\praxis{} is trained in stages. Each stage starts from the previous one; only the
  action expert (stage 2) and the per-robot projections (stage 3) start fresh. Shares are
  coarse fractions of training tokens (Section~\ref{sec:data}).}
  \label{fig:stages}
\end{figure}
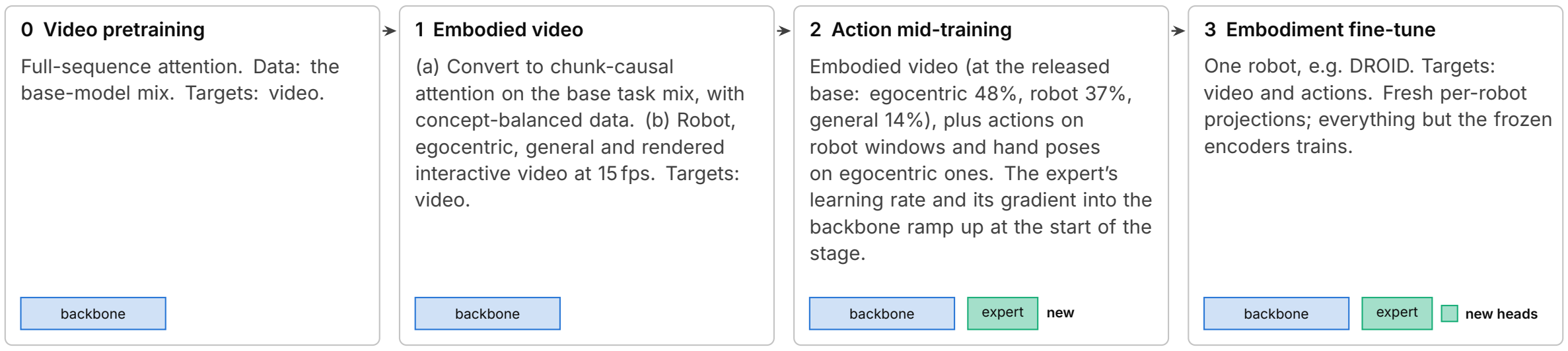

Training has four stages (Figure~\ref{fig:stages}, Table~\ref{tab:stages}).
\begin{enumerate}
  \setcounter{enumi}{-1}
  \item \textbf{Video pretraining} with full-sequence attention (Section~\ref{sec:base}).
  \item \textbf{Embodied-video mid-training.}
        \begin{itemize}
          \item First, we convert the model to chunk-causal attention on the pretraining
                task mix (Section~\ref{sec:cc}). The samples come from a curated refresh of
                the pretraining data. We concept-balance the large image, video and
                video-with-audio tables by clustering their media embeddings (image, visual,
                or joint audio--visual). Within each cluster we remove near-duplicates, cap
                the cluster's share and keep the samples whose media align best with their
                captions.
          \item Then the data changes to robot, egocentric-human, general and rendered interactive video at
                15 frames per second. Training sequences are up to 20\,s long and are
                trained with teacher forcing. Each chunk is predicted from clean copies of
                the chunks before it. All views of a robot are tiled on one canvas.
          \item Every sample is image-and-text-to-video. There are no actions yet.
        \end{itemize}
  \item \textbf{Action mid-training.}
        \begin{itemize}
          \item We attach the action expert with random weights. Robot sources get action
                targets next to their video targets. Each action target gets a dedicated
                action head.
          \item Early in action mid-training, the expert's learning rate and the action
                gradient flowing into the backbone ramp linearly from 0 to 1. This protects
                the video model from the large early gradients of a fresh head.
          \item User inputs on rendered interactive video and 3-D hand poses on egocentric
                video are also action targets, each through its own projections, as are
                joint-space actions on half of the windows of several robots. The robot data
                includes open community robot data. The released mid-trained base checkpoint was
                trained on these targets.
          \item The video loss keeps training throughout, on every window. In addition,
                about 30\% of the stage's training tokens are still video-only tasks
                carried over from the previous stage, so the video model also keeps training on
                footage without action targets.
        \end{itemize}
  \item \textbf{Embodiment fine-tuning} (Section~\ref{sec:finetune}).
\end{enumerate}

\begin{table}[t]
  \centering\small
  \caption{Training stages. Stage 2 is shown at the released mid-trained base checkpoint.}
  \label{tab:stages}
  \begin{tabularx}{\linewidth}{@{}>{\raggedright\arraybackslash}p{3.6cm}>{\raggedright\arraybackslash}X>{\raggedright\arraybackslash}p{4.6cm}@{}}
    \toprule
    Stage & Targets & Trainable \\
    \midrule
    0 Pretraining & image, video, audio & all but the text encoder and VAE \\
    1a Chunk-causal conversion & as stage 0 & as stage 0 \\
    1b Embodied video & video & as stage 0 \\
    2 Actions & video; actions
       (robot, incl.\ joint-space); hands (ego); user inputs (rendered interactive video) & as stage 0 \\
    3 Fine-tune & video + actions & as stage 0 \\
    \bottomrule
  \end{tabularx}
\end{table}

\paragraph{Optimization.}
We use Muon~\citep{muonscalable} for weight matrices and AdamW for embeddings, norms,
heads and routers. Weights and optimizer states are bfloat16, without float32 master
copies, and both optimizers apply their updates with stochastic rounding~\citep{sr_bf16}.
Every stage clips the gradient at a global L2 norm of 1.0. From the action stage on, one
norm is taken over the backbone and the expert together, so both are rescaled by the same
factor. Mid-training uses a flat learning rate of $3\times10^{-4}$ and fine-tuning
$5\times10^{-5}$. Stages 1b and 2 ran on 384--768 H100 GPUs. Wall-clock time was
about two weeks to the checkpoint our DROID release was fine-tuned from and
about three weeks to the released base checkpoint. Mid-training saw about
3.3\,T content tokens (video, text and action tokens; padding excluded).

\subsection{Embodied data}
\label{sec:data}
\label{sec:ego}

The base model's data sources and mix are proprietary. For the mid-training stages we
report the coarse composition and the public datasets we use.

\paragraph{Composition.}
In the mix of the released mid-trained base checkpoint, about 48\% of the
training tokens come from egocentric human video, about 37\% from robot video
and about 14\% from general video. Under 1\% is rendered interactive video
with its user inputs. The earlier save that our DROID release was fine-tuned from had about
58\% egocentric, 18\% robot and 20\% general video. These are target shares of tokens, not of hours. The packer fills each
batch with samples from sources of different resolutions and tries to respect each source's
target share.

\paragraph{Egocentric human video.}
Egocentric video is the largest part of the mix. It shows skilled hands manipulating
objects from a viewpoint close to a robot's head camera, across far more tasks and scenes
than robot data. The mix of the released mid-trained base checkpoint holds about
55k hours of egocentric video. The sources include:
\begin{itemize}
  \item a stereo head-mounted capture with 3-D hand poses;
  \item egocentric recordings with ground-truth sub-task segments;
  \item a curated subset of a permissively licensed public egocentric dataset.
\end{itemize}
The tasks span household, workshop and factory activities: cooking, cleaning, laundry and
textiles, dishwashing, assembly, packaging, electronics and crafts. In the action stage,
21-joint 3-D hand poses on egocentric windows become action targets for the expert through
their own projections.
GR00T 2~\citep{gr00t2} pretrains on about 403k hours of egocentric human video and
reports that real-robot success rises with it.

\paragraph{Robot data.}
Robot data covers single-arm and dual-arm Franka arms, bimanual low-cost arms, handheld
grippers and a long tail of community arms. The mix of the released mid-trained base
checkpoint holds about 6.5k hours of robot video with action labels, plus about
3.1k hours of open community robot data with actions and 4.2k hours
used as video only. Tasks are mostly
tabletop: pick-and-place, sorting, folding, bimanual handover and packing. The public
datasets in the mix include DROID~\citep{droid}, ABC-130K~\citep{abc}, other public robot
datasets and community datasets from the LeRobot hub.

\paragraph{Captions.}
Robot windows are captioned with text that describes the window. In the mix of the released
mid-trained base checkpoint, the captions are a mix of whole-task instructions and chains of
the sub-task instructions that a window spans (ground-truth spans where a source has them).
Each fine-tune then sets its own captions (Section~\ref{sec:posttrain}).

\subsection{Mid-training ablations}
\label{sec:ablations}

We changed the mid-training recipe one piece at a time and judged each change on a fixed
proxy, a short bimanual fine-tune:
\begin{itemize}
  \item each mid-training arm gets the same 10k-step fine-tune;
  \item deployment error is measured on 32 fixed held-out windows and pooled over the last
        three checkpoints;
  \item intervals are paired-bootstrap 95\%;
  \item adoption rules were registered before reading the results.
\end{itemize}
Table~\ref{tab:ablations} lists the six results that shaped the recipe.

\begin{table}[h!]
  \centering\small
  \caption{Key mid-training ablations. $\Delta$ = arm $-$ control in deployment endpoint
  error (cm) on the bimanual proxy unless stated; negative is better; [95\% paired-bootstrap
  CI]. Bold = interval excludes 0.}
  \label{tab:ablations}
  \begin{tabularx}{\linewidth}{@{}Xlll@{}}
    \toprule
    Question (arm vs control) & $\Delta$ & Reading & Kept? \\
    \midrule
    Mid-train on embodied video before fine-tuning (vs fine-tune from the pretrained backbone)
      & \textbf{$-$0.37} [$-$0.54, $-$0.19] & mid-training helps & yes \\
    Actions in mid-training (vs video-only mid-training)
      & $-$0.01 (oracle \textbf{$-$0.09}) & better readout, same video & yes \\
    Mixture-of-Transformers (vs separate expert)
      & +0.01 [$-$0.20, +0.23] & tie at higher cost & no \\
    Shifted video noise schedule (shift 5 vs uniform)$^{a}$
      & \textbf{$-$0.28} [$-$0.48, $-$0.08] & better imagined video & yes \\
    Expert-only sampling (vs joint video+action)$^{b}$
      & \textbf{+0.28} [+0.16, +0.40] & joint denoising matters & no \\
    3-D hand-pose targets on egocentric video
      & $-$0.01 [$-$0.09, +0.08] & tie & later$^{c}$ \\
    \bottomrule
  \end{tabularx}

  \vspace{2pt}
  \raggedright\footnotesize
  $^{a}$ Measured in a fine-tuning lineage; in mid-training it was introduced together with
  the mask change.
  $^{b}$ Video stopped early, actions read off it. On RoboLab-120 the analogous
  ``backbone once'' sampler scored 28.5\% vs 39.3\% ($p = 5\times10^{-8}$).
  $^{c}$ Added to the mix later for coverage, not for a measured gain.
\end{table}

The table supports three readings.
\begin{enumerate}
  \item \textbf{Embodied mid-training helps}, and most of what helps improves the
        \emph{imagined video}, not the action readout. The shifted noise schedule lowers the
        deployment error while the oracle error stays level.
  \item \textbf{Adding actions to mid-training improves the oracle but not deployment}.
        This is the bottleneck of Section~\ref{sec:offline} seen from the training side.
  \item \textbf{Actions inside the backbone tie at a higher cost.} A full
        Mixture-of-Transformers ties the separate expert ({+0.01\cm}) at a higher
        cost, so we kept the separate action expert and leave other architectures as future
        work.
\end{enumerate}
On SimplerEnv, fixing a fifth of the fine-tuning noise draws at full noise gained
7.5 points (Section~\ref{sec:rt1}).

\section{How we evaluate}
\label{sec:eval}

Real-robot evaluation is the ground truth, but it is slow, noisy and hard to reproduce. We
evaluate at three levels, from cheap and frequent to expensive and decisive.

\subsection{Offline metrics}

\paragraph{Oracle versus deployment.}
For a held-out window we predict the next chunk in two ways, on the same episodes, seeds
and context:
\begin{itemize}
  \item \textbf{Deployment.} The model samples the future video jointly with the actions,
        exactly as on the robot.
  \item \textbf{Oracle.} The future video is pinned to the ground truth, noised to the
        sampler's current time ($x_t = (1-t)\,x_0^{\mathrm{GT}} + t\,\epsilon$, re-pinned at
        every step), and only the actions are denoised by the sampler.
\end{itemize}
The oracle error measures how well actions can be read off a perfect future. This is the
inverse-dynamics part of the problem, following mimic-video~\citep{mimicvideo}. The gap
$e_{\mathrm{deploy}} - e_{\mathrm{oracle}}$ measures what the sampled video costs the actions.
Deployment error is the less reliable of the two. A task can usually be achieved through more
than one future, so a sampled future that differs from the recorded one is not necessarily
wrong, yet this metric counts it as error. The \emph{re-read gap} freezes the video that
deployment sampled and lets the expert read it again as if it were the oracle. It tells us
whether the expert can use its own imagined video as well as the real one. The headline
metric is the endpoint error, the Euclidean distance in centimetres between the predicted and
the recorded end-effector position at the last row of each chunk. Both positions are relative
to the pose at the start of the chunk; only xyz is used, rotation and gripper are not
included. We average over the second to fourth chunks of each window, the three that have
recorded history before them, and leave out the first chunk, on 32 fixed held-out windows;
comparisons between models use paired bootstrap intervals. The reference is one teleoperated demonstration per window,
and a small error does not guarantee success in closed loop, so this metric is only a proxy
for task success.

\paragraph{Flow-time loss curves (``U-plots'').}
For each checkpoint we evaluate the flow-matching loss on fixed validation sets at 50 noise
levels. Plotted against $t$, the loss is U-shaped. We summarize it as the mean over
$t \in [0.2, 0.8]$ of the video loss, the action loss with the video noised to the same $t$
(the regime the joint sampler passes through), and the action loss given clean video. A
$5\times5$ grid over (video $t$, action $t$) separates the two dependencies.
U-plots need no sampling, so they run on every saved checkpoint. In our scaling study, the
offline oracle error tracked the validation action loss far better than online
sampled-trajectory error did.

\subsection{Closed-loop simulation}

\begin{itemize}
  \item \textbf{RoboLab-120}~\citep{robolab}: 120 tabletop tasks for a DROID-style
        single-arm robot. For development we run 5 trials per task, not the official protocol;
        these runs reproduce the public leaderboard scores of two public models to within
        1.3 points.
        The official protocol uses 10 trials per task, which we report for the release
        checkpoint. For it we ran the unmodified official RoboLab runner once, and each of the
        1,200 episodes was scored exactly once.
  \item \textbf{LIBERO}~\citep{libero} and \textbf{RoboCasa}~\citep{robocasa}: both are
        part of our mid-training data. We therefore evaluate LIBERO on held-out tasks and
        RoboCasa on seen tasks in new scenes. These are \emph{not} the standard protocols,
        and we do not compare them to published numbers.
  \item \textbf{The released MuJoCo suites}: a DROID-rig simulation with 7 standard and 11
        harder tabletop tasks, 16 seeded scenes and 2 sampler seeds each. The harder tasks
        are calibrated so that the checkpoint solves about 20--60\% of episodes. At this
        level they can show gains or losses.
  \item \textbf{SimplerEnv}~\citep{simplerenv}, Google robot, visual matching: the
        official grid of 864 episodes over 4 tasks, for our RT-1 fine-tune
        (Section~\ref{sec:rt1}). Our harness reproduces the published score of a public
        model, 85.5 mean4~\citep{xiaomir0}, so these numbers compare directly
        with published ones.
  \item \textbf{MolmoSpaces}~\citep{molmospaces}: a simulation benchmark of household
        manipulation. Its competition setup has 320 Franka episodes over 194 distinct tasks
        (116 pick, 144 pick-and-place, 30 open and 30 close episodes) in simulated indoor scenes.
        Positronic ran it on its evaluation platform under the board's competition setup, with
        the policy behind a remote endpoint and inference time charged, and re-ran two other
        world action models on the same 320 episodes in the same order.
\end{itemize}

\paragraph{Pose frames.} The FR3 station and RoboLab report end-effector poses at other tool
points than the Franka flange of the DROID training data. The server maps each pose to the
flange before inference and every target back (Appendix~\ref{app:frames}).

\subsection{Real robots}

\begin{itemize}
  \item \textbf{Single-arm task sets.} During development we tracked two task sets on a
        Franka FR3 station operated by Positronic:
        \begin{itemize}
          \item a standard set of 6 tasks;
          \item a hard set of 10 tasks sampled from the public task list of PhAIL~\citep{phail}, a
                real-robot benchmark on a Franka FR3.
        \end{itemize}
        We ran 5 episodes per task, with binary success within 120\,s and 95\% Wilson
        intervals. We compare within one session (same day, clutter and camera placement,
        arms interleaved), with Fisher exact tests.
  \item \textbf{Head-to-head with FLUX~3 Action.} On the same station we ran \praxis{}
        against FLUX~3 Action~\citep{flux3action} on its published ten single-item tasks,
        the real-robot task set of its report. We ran 10 episodes per task over two
        sessions on the same rig.
  \item \textbf{Bimanual.} A pair of low-cost arms runs a 15-task battery of household
        manipulation tasks at increasing difficulty and a fixed pick-and-place task for A/B
        tests. Scored sessions are in Sections~\ref{sec:astra}, \ref{sec:rtc} and~\ref{sec:qat}.
\end{itemize}

\subsection{Disagreement between the three levels}

The three levels do not always agree:
\begin{itemize}
  \item Offline rankings of fine-tunes did not predict their real-robot ranking.
  \item A grid shift of 8 instead of action guidance scored higher in
        simulation and tied on the real robot in the same session
        (Section~\ref{sec:serving}).
  \item Checkpoints that tie on RoboLab differed on the real robot, partly because of
        session-to-session changes in clutter and camera placement.
\end{itemize}
We use offline metrics to select what to run, simulation to select what to send to a
robot, and real-robot results, together with RoboLab, to decide what to release.

\section{Post-training on DROID, YAM and new robots}
\label{sec:finetune}
\label{sec:posttrain}

A fine-tune adapts the whole mid-trained model to one robot.

\paragraph{Purpose of the stage.} Mid-training sees many robots at once, none in the exact
configuration of a deployment. Each target robot has its own cameras and camera placement,
its own control law and action space, and its own tasks and instructions. A short fine-tune
specializes the shared model to one robot. In our DROID runs, the mid-training checkpoints
themselves did not improve steadily in simulation, while fine-tunes from the same checkpoints
did. Each fine-tune also beat its own starting point on both offline errors
(Sections~\ref{sec:midscale} and~\ref{sec:offscale}). For a robot absent from mid-training,
such as RT-1, the fine-tune also learns the robot's input and output projections from scratch.

\paragraph{What loads and what trains.}
\begin{itemize}
  \item \textbf{Weights.} The backbone and the shared expert load strictly. Only the
        robot's own input and output projections start fresh (SO-101 keeps its mid-training ones,
        Section~\ref{sec:so101}).
  \item \textbf{What trains.} Everything except the frozen text encoder and autoencoder.
        The video loss stays on.
\end{itemize}
We fine-tuned for a single-arm Franka rig on DROID~\citep{droid}, for a bimanual YAM
station, and for two robots absent from all earlier stages. These are Noble Machines' robot,
from 29 minutes of data, and the Google robot of RT-1~\citep{rt1}, which serves as an
externally comparable benchmark. We also fine-tuned for the low-cost SO-101 arm, a robot
already in the mid-training data, and ran it on a real arm.

\subsection{Single-arm Franka (DROID)}

\paragraph{Recipe.}
\begin{itemize}
  \item \textbf{Schedule.} 50k steps at a flat learning rate of $5\times10^{-5}$,
        with no warm-up.
  \item \textbf{Start.} An action mid-training checkpoint from about two weeks into
        stages 1b and 2 (Section~\ref{sec:stages}).
  \item \textbf{Data.} Successful DROID episodes only (about 277 hours), with the
        exterior and wrist cameras, sampled as 20-second clips.
  \item \textbf{Batch.} 128 windows per step on 128 H100s.
  \item \textbf{Captions.} Every window carries the episode's \emph{whole-task}
        instruction.
\end{itemize}
Two findings shaped the recipe:
\begin{itemize}
  \item \textbf{No cooldown.} A cooldown over the last 5k steps was worse in simulation
        (36.7\% vs 41.0\% on RoboLab-120, $p = 0.023$), so the learning rate stays
        flat.
  \item \textbf{End-effector targets.} These performed better than joint targets on offline
        metrics. On the Franka rig, the end-effector pose must use the flange offset and
        orientation of the training data (Appendix~\ref{app:frames}).
\end{itemize}

\paragraph{Lineage.}
The released mid-trained base checkpoint has trained about $0.6\times10^{23}$ FLOPs
more than the checkpoint our DROID release (\emph{C} in Table~\ref{tab:droidlineage}) was
fine-tuned from.

\begin{table}[t]
  \centering\small
  \caption{Single-arm fine-tunes from successive mid-training checkpoints (all 50k steps,
  whole-task captions). Each base is given by the total training compute spent to reach
  it, video pretraining included (as in Figure~\ref{fig:midscale}).
  RoboLab-120: 5 trials per task, one sampler setting (no guidance, grid
  shift 8) and one serving image for every row. Offline: oracle / deployment endpoint error
  (cm) on 32 held-out DROID windows. Real: successes / episodes in October rounds on our FR3
  station (5 per task, 120\,s); rounds differ in clutter and station version, so only
  same-session comparisons are tight. C is the released checkpoint.
  }
  \label{tab:droidlineage}
  \begin{tabular}{@{}lcccc@{}}
    \toprule
    Fine-tune (base FLOPs) & RoboLab-120 & Offline (cm) & Real, std.\ 6 & Real, hard 10 \\
    \midrule
    A ($5.7\times10^{23}$) & 25.5\% & 1.28 / 5.42 & 26/30 & 31/50 \\
    B ($5.9\times10^{23}$) & 35.2\% & 1.10 / 5.76 & 15/30 & 30/50$^{*}$ \\
    C, released ($6.1\times10^{23}$) & 39.2\% & 1.14 / 5.71 & 11/30 & 20/50 \\
    D ($6.4\times10^{23}$) & 41.2\% & 1.05 / 5.29 & -- & 23/50 \\
    \bottomrule
  \end{tabular}

  \vspace{2pt}
  \raggedright\footnotesize
  $^{*}$ With sub-step prompts at test time; 20/50 with plain prompts.
\end{table}

\subsection{Bimanual YAM}
\label{sec:yam}

The released bimanual checkpoint drives the two arms of a YAM station from three cameras, a
top view and both wrists, as three 256$\times$416 tiles. It outputs 20-D end-effector
actions. Each arm moves relative to its own pose at the start of the chunk, and the grippers
are absolute.

\paragraph{Recipe of the released checkpoint.}
\begin{itemize}
  \item \textbf{Start.} A later action mid-training checkpoint
        (Section~\ref{sec:stages}). The backbone and the expert load from it, and the YAM
        projections are re-initialized.
  \item \textbf{Data.} A first 16k steps on the full 2,632 hours of
        three-camera YAM recordings, then 1,375 hours of them for the rest of the
        run.
  \item \textbf{Schedule.} A flat learning rate of $5\times10^{-5}$ with no warm-up or
        anneal, 128 windows per step and the video loss on. The
        released weights average the checkpoints of the last 10k steps, up to step
        86k.
  \item \textbf{Captions.} The chained sub-task captions of the data, e.g.\ ``Pick up the pen
        from the center of the table, then place the pen in the bag''. The checkpoint was
        trained on this form, ``Pick up the X from the center of the table, then place the X
        in the bag'', and the release's examples use it. The server passes the prompt to the
        text encoder as it is, without rewriting it.
  \item \textbf{Serving.} 2 Euler steps, no guidance, unshifted grid, one context chunk;
        chunked execution by default, with real-time chunking as an opt-in schedule
        (Section~\ref{sec:serving}).
\end{itemize}

Scored bimanual sessions are in Sections~\ref{sec:astra}, \ref{sec:rtc} and~\ref{sec:qat}. The
released checkpoint's imagined-video evaluation is in Section~\ref{sec:videoeval}.
Videos of the bimanual policy in control, at 1$\times$ speed, are on our blog post~\citep{praxis1blog}. They
show everyday tasks in which the two arms work together: putting a
comb into a bag; placing a die, a pen and a sponge each on an empty plate; placing a mug
upside down on a tray; placing a teddy bear on a towel; closing a box with its lid; putting a
pepper in a mug; putting a cutting board on a tray; and clearing plastic bottles into a bin.
They are filmed takes, not a scored evaluation.

\subsection{Noble Machines, from 29 minutes of data}
\label{sec:noble}

We fine-tuned \praxis{} for Noble Machines' robot, Moby, on a single task: picking up pieces of
wood and placing them in a container. The training data was 154 teleoperated
episodes recorded in simulation, about 29 minutes in total. After
4,000 fine-tuning steps, about 3.6 hours on 16 GPUs, the
model was evaluated using Noble Machines' evaluation service, which runs policies in a
simulation of Moby and the task. The simulator is stepped synchronously with the policy, so
simulated time does not advance during inference. On two layouts close to its training data,
the model succeeded in all 15 trials. On a harder, longer version of the task,
clearing a whole pile of three planks in a single continuous episode, where each training
episode moves a single plank, it fully succeeded in 8 of 10 episodes.
These results therefore do not reflect the effect of inference latency, and the model has not
yet been run on the physical robot.

\subsection{Google robot on RT-1 (SimplerEnv)}
\label{sec:rt1}

The Google robot is the mobile manipulator on which Google collected the RT-1 data~\citep{rt1}
and trained the RT-1 policy. This data (the fractal dataset) never appeared in our
mid-training mix. SimplerEnv~\citep{simplerenv} scores RT-1 policies in simulation under a
protocol many papers report (Section~\ref{sec:eval}). This makes it our one fine-tune that is
directly comparable to published models.

\paragraph{Recipe.}
\begin{itemize}
  \item \textbf{Init and schedule.} The last mid-training checkpoint, a flat learning rate of $5\times10^{-5}$ and about 128 windows
        per step on 4 nodes. The robot's own projections are re-initialized.
  \item \textbf{Data.} The full fractal training split (about 78k episodes,
        94.5 hours at the dataset's 10\,fps, 578 instructions), head
        camera only, with the whole-task instruction on every window. The robot runs at
        about 3\,Hz. Each recorded step becomes one model frame, so a 24-row chunk is 24
        robot steps.
  \item \textbf{Actions.} Base-frame end-effector pose and gripper relative to the chunk
        start, normalized as in Section~\ref{sec:actions}.
  \item \textbf{Sampling.} 4 Euler steps, text-only guidance 3, shift 8, three past
        chunks of context, the whole chunk executed. At evaluation the gripper command is
        binarized with hysteresis.
\end{itemize}
Four findings shaped the recipe:
\begin{itemize}
  \item \textbf{Mid-training matters most.} Started from the pretrained backbone instead, the
        same recipe scores 21.6 points lower at the 5,000-step checkpoint of the 10k-step run
        ($p = 8\times10^{-35}$) and never passes 33. An earlier mid-training
        checkpoint, the one our DROID release was fine-tuned from, is 12 points
        lower at 5,000 steps ($p = 10^{-11}$).
  \item \textbf{Point mass at full noise.} Fixing 20\% of the training noise draws
        at $t = 1$, for video and actions independently, gains 7.5 points at 5,000
        steps ($p = 4\times10^{-5}$), mostly on the apple and drawer tasks.
  \item \textbf{Weight averaging.} A linearly ramped average over the second half of the
        saves beats the last save by 4--16 points on every run we tried.
  \item \textbf{Small data overfits early.} Held-out action loss bottoms out after about
        27 passes over RT-1, against 43--47 for DROID fine-tunes.
        Image augmentation (one random crop to 95\% of the frame and one colour jitter per
        training window, the same for all its frames and views) trades coke and move-near
        for drawer and apple. The final model is trained without it.
\end{itemize}

\begin{table}[t]
  \centering\small
  \caption{SimplerEnv Google robot, visual matching (official 864-episode grid; success \%).
  mean4 = mean of coke, move near, drawer (open and close averaged) and apple in drawer, the
  average published since CogACT~\citep{cogact}. Ours: one training seed, step 30k, weight
  averaged, binary gripper with hysteresis at evaluation (sampler seed 0; seed 5 gives
  77.8, and pooled over both seeds the binary gripper adds 2.7 points,
  $p = 0.007$). Published rows as printed. FLUX~3 Action: fine-tuned by us on the same data with Black
  Forest Labs' published DROID recipe and scored with its own sampler; best of the
  checkpoints scored every 5k steps (15k; the run stopped at 22k of 30k steps).}
  \label{tab:rt1}
  \begin{tabular}{@{}lccccc@{}}
    \toprule
    Model & Coke & Move near & Drawer$^{*}$ & Apple & mean4 \\
    \midrule
    \praxis{} & \textbf{98.3} & 81.7 & 56.5 & 83.3 & 80.0 \\
    \quad without binary gripper & 96.3 & 79.6 & 54.2 & 77.8 & 77.0 \\
    \midrule
    RT-1 converged~\citep{simplerenv} & 85.7 & 44.2 & 73.1 & 6.5 & 52.4 \\
    VideoVLA~\citep{videovla} & 92.3 & 82.9 & 66.2 & 50.9 & 73.1 \\
    World Tokens~\citep{worldtokens} & 91.0 & 65.0 & 78.7 & 93.5 & 82.0 \\
    FLUX~3 Action, fine-tuned on the same data (ours) & 70.0 & 44.2 & 38.9 & 5.6 & 39.7 \\
    \bottomrule
  \end{tabular}

  \vspace{2pt}
  \raggedright\footnotesize
  $^{*}$ Mean of opening and closing the drawer, as in the published rows, which report only
  the mean. \praxis{} opens it in 35.2\% and closes it in 77.8\% of
  episodes (33.3 and 75.0 without the binary gripper); RT-1 converged,
  60.1 and 86.1; FLUX~3 Action, 17.6 and 60.2.
\end{table}

\begin{figure}[t]
  \centering
  \includegraphics{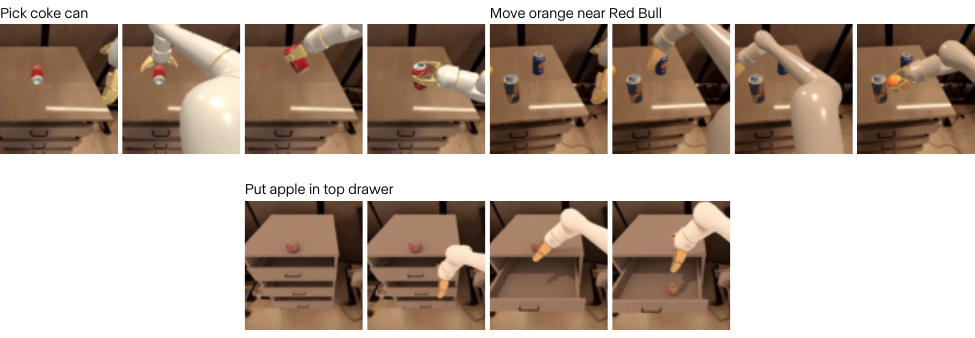}
  \caption{\praxis{} fine-tuned on RT-1, in control of the Google robot in SimplerEnv
  (simulation, head camera): one episode each of three tasks, frames from start to end.
  Selected episodes; success rates are in Table~\ref{tab:rt1}.}
  \label{fig:rt1rollouts}
\end{figure}

Table~\ref{tab:rt1} shows the result. The best model scores 80.0 mean4
(77.0 without the binary gripper), 28 points above RT-1 itself. Among
published policies built on video or world models, only World Tokens is higher. Our largest
remaining gap is opening the drawer. Our harness reproduces a public checkpoint's published
score (Section~\ref{sec:eval}), so the numbers compare directly.
We ran one training seed, so the variance between fine-tuning runs is not measured.
Figure~\ref{fig:rt1rollouts} shows one episode each of three of the tasks.

\FloatBarrier
\subsection{SO-101}
\label{sec:so101}

SO-101 is a low-cost, open-source single arm built for hobbyists and researchers. Unlike
Noble Machines' robot and RT-1, it is not new to \praxis{}. Its community recordings are part
of the data in the mid-training mix (Section~\ref{sec:data}). The fine-tune
specializes the model to this arm and to new camera views, and we ran it on a real arm.

\begin{figure}[t]
  \centering
  \includegraphics{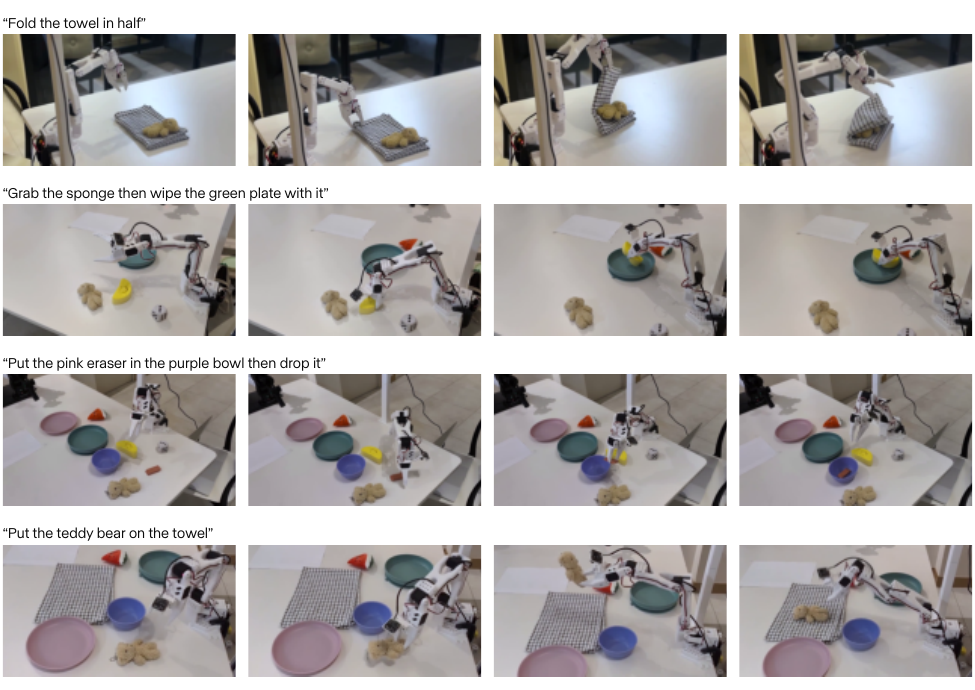}
  \caption{\praxis{} fine-tuned on SO-101, in control of a real arm: scene camera, frames from
  early to late in each clip, one instruction per row. Filmed takes, not a scored
  evaluation.}
  \label{fig:so101}
\end{figure}

\paragraph{Data and recipe.}
\begin{itemize}
  \item \textbf{Data.} Public SO-100 and SO-101 datasets from the LeRobot hub: 3,956
        datasets from 1,783 contributors, about 1,260 hours, mostly at
        30\,fps and 640$\times$480. Each has one to three scene cameras, and 2,438 of them
        (about 860 hours) also have a wrist camera.
  \item \textbf{Camera labels from video.} We label each camera from its video rather than its
        name, with a motion check (the share of static pixels over 64 frames) and a zero-shot
        CLIP appearance check. A camera counts as a wrist view only when both agree. Spot
        checks put the error at a few percent. This finds a wrist view in about 62\% of the
        datasets, more than camera names alone would give.
  \item \textbf{Overlap with mid-training.} The fine-tune data is a subset of the mid-training
        data, the same clips and windows restricted to the SO-100 and SO-101 datasets. Only the
        views are new: the scene camera and, when present, the wrist camera as a second view.
  \item \textbf{Fine-tune data.} We hold out 102 whole datasets (64
        hours, about 5\% of the SO-arm hours) for validation. The fine-tune never
        trains on them, but mid-training saw their training episodes. The fine-tune uses the
        training episodes of the rest, about 1,070 hours from 3,814
        of the remaining 3,854 datasets. Each sample uses one scene camera, plus the wrist camera when present.
        Datasets with a wrist camera are also sampled with the scene camera alone, so one model
        runs with or without a wrist camera.
  \item \textbf{Recipe.} A full fine-tune of the released mid-trained base model on
        32 H100s. The arm keeps the input and output projections it learned in
        mid-training; they are not re-initialized. The learning rate is $5\times10^{-5}$, flat
        after a 200-step linear warm-up, with the mid-training optimizer (Muon and
        AdamW, Section~\ref{sec:stages}) and gradient clipping at 1.0. As for RT-1,
        20\% of the noise draws are fixed at $t = 1$, for video and actions.
        Each step takes 64 windows in packs of up to 16,384 tokens, and we
        keep an exponential moving average (EMA) of the weights with decay 0.999. The run is
        scheduled for 100k steps. The model we filmed is the EMA weights of the save
        at step 64k.
  \item \textbf{Sampling.} EMA weights in bfloat16; video guidance 4, action guidance 1
        (off), shift 12.5 and 4 denoising steps; one chunk of video history, and all 24 rows of
        each chunk executed per call; the scene and wrist cameras, or the scene camera alone.
        This is SO-101's own setting. Sampler settings are per robot
        (Section~\ref{sec:serving}), and the DROID checkpoint uses two steps.
  \item \textbf{Actions and instructions.} The policy predicts the five joints, as offsets from
        the current state, and the gripper at 15\,Hz, in 1.6\,s chunks. The instruction is the
        clip's task, or auto-captioned sub-steps inside each training window.
\end{itemize}
Our blog post~\citep{praxis1blog} shows videos of the policy in control on one instruction each,
played at 1$\times$, with no special camera placement or calibration: folding a towel in half,
grabbing a sponge and wiping a plate with it, putting a pink eraser in a bowl and putting a
teddy bear on a towel (Figure~\ref{fig:so101}). They are filmed takes, not a scored
evaluation. The imagined-video evaluation in
Section~\ref{sec:videoeval} uses this same checkpoint.

\section{Results}
\label{sec:results}

Unless marked otherwise, every single-arm result in this section comes from one checkpoint,
\praxis{} fine-tuned on DROID (C in Table~\ref{tab:droidlineage}), the released single-arm
checkpoint. We test it in simulation on RoboLab-120 and MolmoSpaces, and on a real Franka FR3
station operated by Positronic.

\begin{table}[tp]
  \centering\small
  \caption{Main results. Single-arm rows: the released DROID checkpoint at its released
  settings unless noted. Successes / episodes with 95\% Wilson intervals; baselines under
  the same protocol.}
  \label{tab:main}
  \begin{tabularx}{\linewidth}{@{}>{\raggedright\arraybackslash}p{4.3cm}>{\raggedright\arraybackslash\leavevmode}p{2.6cm}>{\raggedright\arraybackslash\leavevmode}X@{}}
    \toprule
    Benchmark (protocol) & \praxis{} & Baselines \\
    \midrule
    RoboLab-120~\citep{robolab} (NVIDIA leaderboard, official protocol, 10 trials per task)
      & 555/1200\newline 46.25\% [43.4,~49.1]$^{a}$
      & World action models: FLUX~3 Action~\citep{flux3action} 42.9\%, Atomic-WAM
        39.6\%, OASIS WAM 39.0\%, Cosmos~3 Nano 36.8\%,
        DreamZero~\citep{dreamzero} 25.7\%. Open-weight VLAs: $\pi_{0.5}$~%
        \citep{pi05} 28.0\%, GR00T N1.6~\citep{gr00tn1} 7.2\% \\
    \addlinespace[3pt]
    MolmoSpaces~\citep{molmospaces}, competition setup, 320 episodes, run by Positronic
      (Section~\ref{sec:molmospaces})
      & 147/320\newline 45.9\% [40.6,~51.4]$^{c}$
      & Same setup: FLUX~3 Action 24.1\%, Cosmos3-Nano 22.5\%. Board
        baselines: MolmoAct2 30.6\%, GR00T N1.7 25.3\%, $\pi_{0.5}$
        17.8\%, Galaxea G0.5 15.6\% \\
    \addlinespace[3pt]
    Real Franka FR3 (Positronic), FLUX~3 Action's published 10 single-item tasks, 10 episodes each,
      at video guidance 1 or 3 and grid shift 8 (not the released setting)
      & {\hhPraxis/\hhN}\newline [{\hhPraxisCI}]$^{b}$
      & FLUX~3 Action {\hhFlux/\hhN} [{\hhFluxCI}] \\
    \addlinespace[3pt]
    SimplerEnv Google robot~\citep{simplerenv}, visual matching (official, mean4); RT-1
      fine-tune of the released base (Section~\ref{sec:rt1})
      & 80.0
      & FLUX~3 Action, fine-tuned on the same data, 39.7; RT-1~\citep{rt1} 52.4 \\
    \addlinespace[3pt]
    Noble Machines robot, simulation; fine-tuned from 29 minutes of data (Section~\ref{sec:noble})
      & 15/15 (two layouts close to the training data), 8/10 (a harder,
        longer version of the task)$^{d}$ & -- \\
    \addlinespace[3pt]
    \bottomrule
  \end{tabularx}

  \vspace{2pt}
  \raggedright\footnotesize
  $^{a}$ The top world action model and the top open-source robot foundation model on the
  leaderboard as of 11 November 2026; third among open-source entries. The four entries above
  it are two agents that drive a frontier model directly (AMP1, SenseNova-RoboRSI) and two
  closed models (Lakeside, a latent world model, and BiMind v0.5, a VLA).
  NVIDIA's concurrent GR00T 2~\citep{gr00t2} self-reports 47.4\% on RoboLab-120 in its
  whitepaper; it is not on the leaderboard as of our release, and its weights are not public as of
  11 November 2026.
  $^{b}$ Pooled over two sessions on the same rig on 2 November: {\hhAMPraxis/\hhSessionN} vs
  {\hhAMFlux/\hhSessionN} in the morning, {\hhPMPraxis/\hhSessionN} vs {\hhPMFlux/\hhSessionN} in the afternoon
  (pooled two-sided Fisher $p = {\hhP}$). In these sessions \praxis{} ran without
  action guidance at grid shift 8, with video guidance 1 (morning) and 3 (afternoon), not
  the released setting. Other real-world sessions are not part of this comparison. In a
  20-task round on 3--4 November (3 episodes per task, 240\,s), \praxis{} succeeded in
  {\rrNovPraxis/\rrNovN} at the released setting and in {\rrNovPraxisAlt/\rrNovN} at video guidance 3,
  shift 8, FLUX~3 Action in {\rrNovFlux/\rrNovN}, Cosmos3-Nano in {\rrNovCosmos/\rrNovN}, DreamZero in
  {\rrNovDreamZero/\rrNovN} and $\pi_{0.5}$ in {\rrNovPi/\rrNovN}. A 26 October round compared our own
  fine-tunes on our two task sets (Table~\ref{tab:droidlineage}). 
  $^{c}$ The board also ranks 16 competition team entries above \praxis{}
  (50.0--70.9\%); it names no model for them (Section~\ref{sec:molmospaces}).
  $^{d}$ The simulator is stepped synchronously with the policy, so these results do not reflect
  inference latency.
\end{table}
Table~\ref{tab:main} summarizes the results.

\subsection{RoboLab-120}
\label{sec:robolab}
Under the official RoboLab-120 protocol of 10 trials per task, \praxis{} solved
555 of 1,200 episodes (46.25\%). This is the highest of any world action
model and of any open-source robot foundation model on the
leaderboard\footnote{\url{https://research.nvidia.com/labs/srl/projects/robolab/leaderboard.html}}.
FLUX~3 Action follows at 42.9\%. It is also ahead of every open-weight VLA on
the board, including $\pi_{0.5}$ and GR00T N1.6. Four entries score higher (footnote~a). The
top two, AMP1 (86.0\%) and SenseNova-RoboRSI (57.1\%), are agents that
drive a frontier model directly rather than trained policies. Such agents are slow. On
a comparable tabletop benchmark (RoboDojo), the SenseNova team reports about
55 minutes of computation per episode for 8--76\,s of commanded motion,
and notes that this cost limits deployment where real-time control is
needed~\citep{sensenovaastra}. \praxis{} computes each 1.6\,s chunk of motion in
about 0.15\,s round trip on one H100 with streamed observations
(Section~\ref{sec:serving}). The other two, Lakeside
(51.0\%) and BiMind v0.5 (49.2\%), are closed models trained partly on
simulation data; BiMind v0.5 was fine-tuned on RoboLab data.

\subsection{MolmoSpaces}
\label{sec:molmospaces}
On MolmoSpaces, run by Positronic on the board's competition setup, \praxis{} solved
147 of 320 episodes (45.9\%, Table~\ref{tab:molmo}). This is ahead of
FLUX~3 Action (24.1\%) and Cosmos3-Nano (22.5\%), which Positronic
re-ran on the same setup and the same 320 episodes, and ahead of all four baselines on the
board: MolmoAct2, GR00T N1.7, $\pi_{0.5}$ and Galaxea G0.5. Each comparison is paired over
the same episodes, and every difference is statistically significant (two-sided McNemar
$p < 10^{-5}$). Sixteen competition team entries score higher; the board names no model for
them (Table~\ref{tab:molmo}, footnote~c).

On a fixed 100-episode sample of the same benchmark, the released setting scored highest of
the three sampler settings we compared (Table~\ref{tab:molmoguidance}). The three settings
fall in the same order as in the guidance search (Section~\ref{sec:guidance}), although the lowest one
also ran with a different camera view. The lead of the released setting over video guidance 3
at shift 8 is not statistically significant on this sample (52 vs 45 of
100, $p = 0.19$).

\begin{table}[t]
  \centering\small
  \caption{MolmoSpaces, competition setup (320 episodes over 194 distinct tasks; \praxis{} with
  chunked execution). Our run and
  the FLUX~3 Action and Cosmos3-Nano reruns served the policy from a remote endpoint with
  inference time charged; board baselines ran the same episode list, but their camera side and
  serving settings are not verified (footnote~d). Successes / episodes
  with 95\% Wilson intervals ($z = 1.96$). Every row ran the same 320 episodes in the same
  order, so each model is compared with \praxis{} episode by episode: ``\praxis{} only'' and
  ``other only'' count the episodes that only one of the two solved. Every paired difference
  has two-sided exact McNemar $p < 10^{-5}$.}
  \label{tab:molmo}
  \begin{tabular}{@{}llccc@{}}
    \toprule
    Model & Row source & Successes & Success [95\% CI] & \praxis{} only / other only \\
    \midrule
    \textbf{\praxis{}} (praxis-1-droid, released setting) & our run & \textbf{147/320}
      & \textbf{45.9\%} [40.6, 51.4]$^{c}$ & -- \\
    MolmoAct2$^{a}$ & board baseline$^{d}$ & 98/320 & 30.6\% [25.8, 35.9]
      & 78 / 29 \\
    GR00T N1.7 & board baseline$^{d}$ & 81/320 & 25.3\% [20.9, 30.4]
      & 92 / 26 \\
    FLUX~3 Action & same-setup rerun$^{b}$ & 77/320 & 24.1\% [19.7, 29.0]
      & 89 / 19 \\
    Cosmos3-Nano & same-setup rerun$^{b}$ & 72/320 & 22.5\% [18.3, 27.4]
      & 94 / 19 \\
    $\pi_{0.5}$ & board baseline$^{d}$ & 57/320 & 17.8\% [14.0, 22.4]
      & 106 / 16 \\
    Galaxea G0.5 & board baseline$^{d}$ & 50/320 & 15.6\% [12.1, 20.0]
      & 108 / 11 \\
    \bottomrule
  \end{tabular}

  \vspace{2pt}
  \raggedright\footnotesize
  $^{a}$ Positronic notes that MolmoAct2 may be fine-tuned for this simulator.
  $^{b}$ Re-run by Positronic on 8 November on the competition setup.
  $^{c}$ The board snapshot of 7 November ranks 16 competition team entries above \praxis{}
  (50.0--70.9\%) and names no model for them. Positronic considers top entries on
  this board probably overfit to the simulator. In an earlier robot check (2--6 November, an
  earlier board snapshot), it selected nine teams that were then above the best baseline: all
  nine scored below $\pi_{0.5}$ and GR00T N1.7 on its RoboLab check, and together they succeeded
  in 5 of 45 real-robot episodes.
  $^{d}$ Episodes match ours one to one (same tasks, same order); the camera side and serving
  settings of these submissions are not verified.
\end{table}

\begin{table}[t]
  \centering\small
  \caption{Sampler settings on MolmoSpaces: the released DROID checkpoint, 2 Euler steps, one
  context chunk, on the same 100 competition episodes for every setting (a fixed random sample
  of the 320, 77 distinct tasks). Successes with 95\% Wilson intervals ($z = 1.96$); $p$:
  two-sided exact McNemar test against the released setting. The raw rates come from a
  different task mixture than the 320 episodes of Table~\ref{tab:molmo} and should not be
  read as a change in performance.}
  \label{tab:molmoguidance}
  \begin{tabular}{@{}lcccc@{}}
    \toprule
    Setting (action / video guidance, grid shift) & Successes & Success [95\% CI]
      & Released only / other only & $p$ \\
    \midrule
    \textbf{1 / 4, shift 12.5 (released)} & \textbf{52/100}
      & \textbf{52.0\%} [42.3, 61.5] & -- & -- \\
    1 / 3, shift 8 & 45/100 & 45.0\% [35.6, 54.8] & 14 / 7
      & 0.19 \\
    1 / 1, shift 8$^{a}$ & 34/100 & 34.0\% [25.5, 43.7]
      & 30 / 12 & 0.008 \\
    \bottomrule
  \end{tabular}

  \vspace{2pt}
  \raggedright\footnotesize
  $^{a}$ This run received the right exterior camera and the other two the left, so its gap
  mixes the sampler setting with the camera view.
  In an earlier 20-episode pick-only screen (the same 20 episodes per setting), six settings at
  action guidance 1 scored between 7 and 12 of 20: video guidance / shift
  3 / 8 12, 5 / 17.5 10, 4 / 12.5 (released) 9, 5 / 12.5
  9, 4 / 10 8 and 5 / 8 7. None of the differences from the
  released setting was statistically significant (McNemar $p \geq 0.45$), and the camera view
  also varied across these runs.
\end{table}

\subsection{Real robot}
\label{sec:realrobot}
Our main real-world result is a head-to-head with FLUX~3 Action~\citep{flux3action}, which
Black Forest Labs reported in September 2026 as a new RoboLab-120 state of the art. On a
Franka FR3 station operated by Positronic, we ran \praxis{} on FLUX~3 Action's published ten
single-item tasks, 10 episodes each, over two sessions on the same rig on 2 November. Pooled,
\praxis{} succeeded in {\hhPraxis} of \hhN{} episodes and FLUX~3 Action in
{\hhFlux} (Fisher $p = {\hhP}$). That is a competitive success rate, not a
clear win (per-session counts in footnote~b). Our blog post~\citep{praxis1blog} also shows videos of the released checkpoint on the
same station on everyday tasks, at 1$\times$ speed with the policy in control: putting a
spoon in a mug, a pen in a cup, a fork on a plate and a yellow block in a blue cup, putting a
marker on the table, closing a drawer and moving a cup to the right.

\subsection{Comparison with a frontier LLM agent}
\label{sec:astra}
Frontier multimodal models can now drive robot arms zero-shot through tool or code
interfaces. GPT-6 Astra placed above every public entry on RoboDojo when first evaluated, with
22.5\% success~\citep{astraroboDojo}, and reaches 76.0\% on
RoboTwin~2.0~\citep{astradirectcontrol}. These general agents now lead the RoboLab-120 leaderboard
(top two entries, 86.0\% and 57.1\%; Section~\ref{sec:results}). Their
drawbacks are latency and cost. On the AA-Robotics benchmark, Astra took
30 minutes and cost \$16.36 per tabletop task; a person took
20\,s~\citep{aarobotics}. \citet{astradirectcontrol} also find Astra too slow for
practical deployment. To measure this gap ourselves, we ran \praxis{} and GPT-6 Astra
on the same bimanual YAM station, through the same console, on the same three tasks
(Table~\ref{tab:astra}). Over 30 episodes each, Astra took
16.4$\times$ longer to finish a task (95\% CI 12.8--20.9$\times$) and cost
58$\times$ more per completed task (31--133$\times$).

\begin{table}[t]
  \centering\small
  \caption{\praxis{} (with real-time chunking) against GPT-6 Astra on the same YAM station and tasks, 10
  episodes per task for each system. Time averages successful episodes, from when the policy
  takes control until the episode ends (min:s). Cost per completed task counts every episode,
  failures included: episode wall time on one H100 at \$3.95 per hour for \praxis{} (idle
  endpoint time excluded) and the API bill for Astra (low effort, standard tier). All three:
  time averaged over all successful episodes, cost = total spend / total successes; 95\%
  stratified-bootstrap CIs over episodes 12.8--20.9$\times$ for time and
  31--133$\times$ for cost. Ratios use unrounded values. Astra's console caps its
  joint speed at 0.18\,rad/s, against peaks of 1.1--1.4\,rad/s for
  \praxis{}, so part of the time gap is the cap. Six Astra pen-cap runs outside the trial sheet
  are excluded; counted as failures, the cost ratio is 66$\times$.}
  \label{tab:astra}
  \setlength{\tabcolsep}{4.5pt}
  \begin{tabular}{@{}lcccccccc@{}}
    \toprule
     & \multicolumn{2}{c}{Successes} & \multicolumn{3}{c}{Average time to finish} & \multicolumn{3}{c}{Cost per completed task} \\
    \cmidrule(lr){2-3}\cmidrule(lr){4-6}\cmidrule(l){7-9}
    Task & \praxis{} & Astra & \praxis{} & Astra & Ratio & \praxis{} & Astra & Ratio \\
    \midrule
    Pen cap & 8/10 & 7/10 & 0:15 & 7:04 & 28$\times$ & \$0.08 & \$4.34 & 53$\times$ \\
    Sponge in bag & 10/10 & 10/10 & 0:22 & 4:17 & 11.5$\times$ & \$0.02 & \$1.78 & 72$\times$ \\
    Die in bag & 10/10 & 10/10 & 0:11 & 2:45 & 15.3$\times$ & \$0.01 & \$0.91 & 77$\times$ \\
    \midrule
    All three & 28/30 & 27/30 & 0:16 & 4:26 & 16.4$\times$ & \$0.04 & \$2.12 & 58$\times$ \\
    \bottomrule
  \end{tabular}
\end{table}
The two are complementary: an agent can plan a new task, and a fast policy like \praxis{}
can carry out each step in real time.
We are studying how to pair them; preliminary probes are in Appendix~\ref{app:brain}.

\begin{figure}[t]
  \centering
  \includegraphics{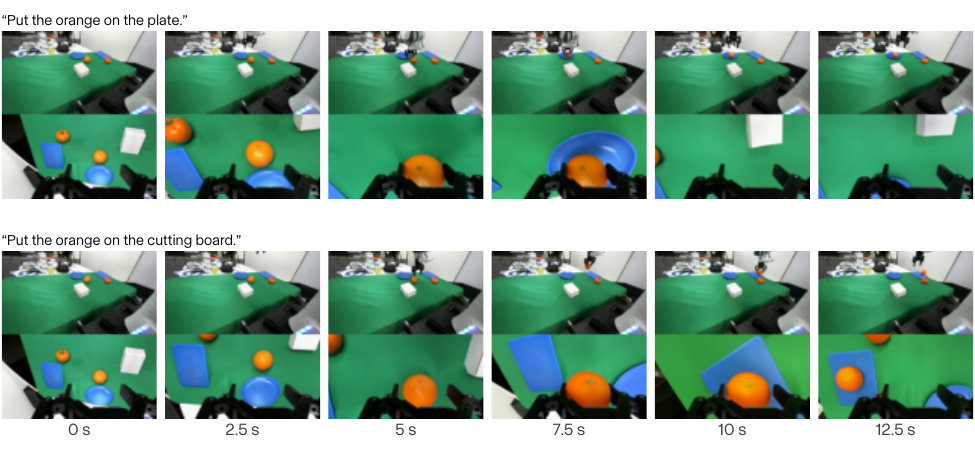}
  \caption{\praxis{} imagines the future it acts on. From one first frame of a built DROID
  scene (left column), \praxis{} fine-tuned on DROID rolls itself out for 12.6\,s, predicting
  video (exterior above wrist view) and actions together, with no ground truth after the first
  frame. The same first frame with two instructions gives two different imagined futures: the
  orange put on the plate or on the cutting board. The judge of Section~\ref{sec:videoeval}
  counts both as following the instruction. Every frame after the first is generated.}
  \label{fig:qual}
\end{figure}

\section{Offline evaluation}
\label{sec:offline}

Alongside closed-loop benchmarks, we evaluate the model open loop in two ways: the accuracy
of its actions, and whether the future it imagines follows the instruction (setup and caveats
in Section~\ref{sec:eval}).

\subsection{Evaluating generated actions}
\label{sec:offactions}

\begin{figure}[t]
  \centering
  \includegraphics{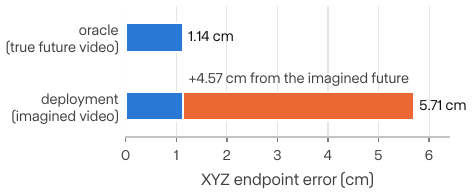}
  \caption{Given the true future, the action expert is accurate to about 1\,cm. Almost all
  deployment error comes from the future the video model imagines. The released
  single-arm checkpoint: XYZ endpoint error, mean over chunks 2--4 of 32 held-out DROID
  windows.}
  \label{fig:oracle}
\end{figure}

Figure~\ref{fig:oracle} shows the central result.
\begin{itemize}
  \item \textbf{Oracle vs deployment.} For the released checkpoint, the action error is
        {1.14\cm} given the true future and {5.71\cm} given its own
        imagined future. With the real future, the error is about one fifth as large.
        Across the four fine-tunes of Table~\ref{tab:droidlineage}, oracle error drops from
        1.28 to {1.05\cm} with later mid-training bases, while deployment
        error stays between 5.3 and {5.8\cm} with no clear trend.
  \item \textbf{Re-read gap.} In earlier fine-tunes, we froze the imagined future and let
        the expert read it again as if it were the true future (Section~\ref{sec:eval}). This
        changed the error by less than {0.15\cm}: the expert reads its own imagined
        future as well as the true one, so the gap comes from \emph{which} future is sampled.
        
  \item \textbf{Low variance.} In the same earlier fine-tunes, deployment error has low
        variance across sampling seeds: about 85\% of it is reproduced by every seed
        for a given window.
\end{itemize}
This is an offline diagnostic and does not by itself explain closed-loop failures.
The training-side ablations agree (Table~\ref{tab:ablations}). Adding actions to
mid-training improves the oracle but not deployment, and the changes that lower deployment
error leave the oracle unchanged, so they act through the imagined video rather than the
action readout. Together, these results say where to invest: in
the world model, through more and better embodied video, not in a better action head.

\subsection{Offline evidence on scaling}
\label{sec:offscale}

Section~\ref{sec:scaling} reports closed-loop success for checkpoints trained with more
mid-training compute. Here we report offline action error for the same checkpoints, and a
controlled study of how much pretraining video helps.

\begin{figure}[t]
  \centering
  \includegraphics{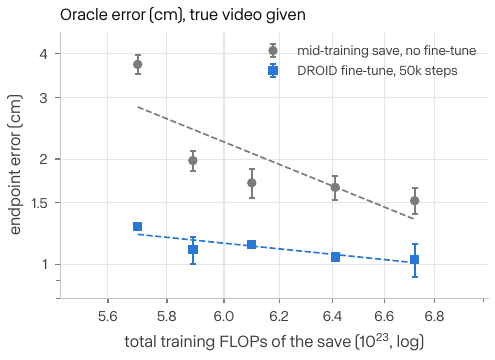}
  \caption{Oracle endpoint error of the five mid-training saves of Figure~\ref{fig:midscale},
  without a fine-tune (grey) and after a 50k-step DROID fine-tune (blue; the third is the
  released checkpoint), against the total training FLOPs of the save, log-log: 32 held-out
  DROID windows, mean over chunks 2--4, SEM where available. Dashed grey: the fitted trend of
  the saves without a fine-tune; dashed blue: of the fine-tunes; both a guide rather than a law.
 }
  \label{fig:droidoffline}
\end{figure}

\paragraph{Mid-training compute.} Figure~\ref{fig:droidoffline} shows the offline errors of
the five DROID fine-tunes of Section~\ref{sec:scaling}. Oracle error
fell from 1.28 at the earliest save to about 1.0--{1.1\cm} at
the later ones, which are within noise of each other. Each fine-tune
had lower oracle and deployment error than the mid-training checkpoint it started from.
Deployment error, in contrast, did not fall with more mid-training: after fine-tuning it was
5.0 to {5.8\cm} for all five saves, with no consistent trend, against
6.3 to {7.3\cm} before fine-tuning. The differences between saves are
within the per-chunk standard error of this metric (about 0.6--{1.0\cm},
measured on the released fine-tune).

\begin{figure}[t]
  \centering
  \includegraphics{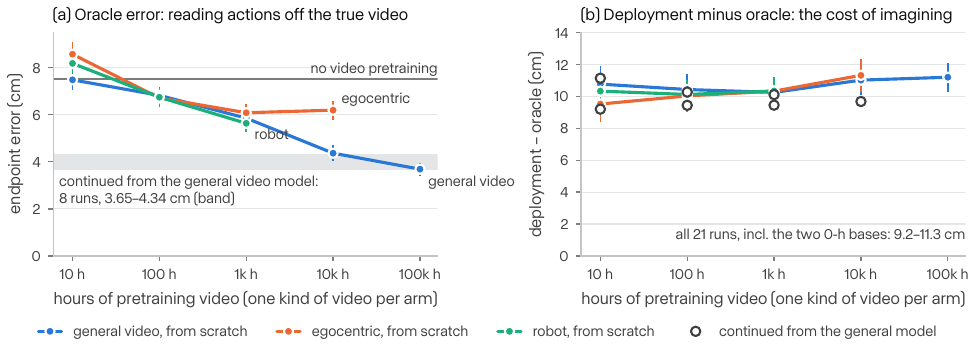}
  \caption{More video improves how well actions can be read off the video model (oracle
  error), for general video alone. The cost of imagining the future (deployment minus oracle)
  does not shrink with pretraining hours at this scale. (a, b) 21 policies on a 20B dense
  predecessor, one per pretraining checkpoint, each fine-tuned for 15k steps; mean $\pm$
  SEM over 93 held-out window-chunk pairs.}
  \label{fig:scaling}
\end{figure}

\paragraph{Pretraining video, on a dense predecessor.}
We ran a controlled data-scaling study on a 20B dense video model from the same family as our
backbone, to test whether video pretraining matters for the policy
(Figure~\ref{fig:scaling}a). This study informed our decision to start \praxis{} from the
video-pretrained checkpoint rather than from scratch.
\begin{itemize}
  \item \textbf{Arms.} Five pretraining arms each see only one kind of video: robot,
        egocentric or general video from scratch, and robot or egocentric video continued from
        the general video model.
  \item \textbf{Checkpoints.} Each arm saves a checkpoint at 10, 100 and 1k hours of video seen; the
        egocentric and general-video arms also at 10k hours, and the general-video arm at 100k hours.
  \item \textbf{Scoring.} Each checkpoint is fine-tuned into a single-arm policy for 15k
        steps and scored on the same held-out windows with the oracle-versus-deployment
        protocol of Section~\ref{sec:eval}.
\end{itemize}
The study gives four results.
\begin{enumerate}
  \item \textbf{Every kind of video improves the policy from scratch, and about equally.}
        Pretraining from scratch on egocentric, general or robot video alone lowers oracle error
        at every step from 10 to 1k hours, by about the same amount. At 100 hours the three
        arms sit at {6.83, 6.72 and 6.75\cm} and at 1k hours at
        {5.86, 6.09 and 5.64\cm} (general, egocentric, robot), against
        {7.53\cm} for a policy with no video pretraining. The arms differ by
        under {0.5\cm} at matched hours.
  \item \textbf{General video alone keeps improving the oracle.} From scratch, oracle error falls with
        general-video hours: {7.49, 6.83, 5.86, 4.37 and 3.69\cm} at 10, 100, 1k, 10k and
        100k hours. At 100k hours it matches or beats initializing from the general video
        model ({3.65--4.34\cm}), and the validation action loss is the lowest of
        all 21 runs.
  \item \textbf{Initialization dominates at small scale.} Starting from the general video
        model, extra robot or egocentric video (up to 10k hours) leaves the policy flat.
        From scratch, robot and egocentric video both improve to 1k hours, and egocentric
        video flattens between 1k and 10k hours ({6.09 vs 6.20\cm}).
  \item \textbf{The cost of imagining the future is unchanged} (Figure~\ref{fig:scaling}b).
        Deployment minus oracle
        error stays at {9--11\cm} in every run, whatever the data and the
        hours.\footnote{These are short 15k-step fine-tunes of a predecessor model, so
        their absolute errors are larger than \praxis's.}
\end{enumerate}
GR00T 2~\citep{gr00t2} likewise finds little real-robot change from 0.9k to
8.1k hours of human video, but a clear gain from 8.1k to 84k
hours, beyond the range we tested.
In this regime, pretraining improves the action \emph{readout} but not yet the video
prediction that deployment acts on. Mid-training on embodied video is meant to close this gap.

\subsection{Evaluating generated videos}
\label{sec:videoeval}

The offline metrics above evaluate the predicted actions. Here we evaluate the predicted
video alone: we check whether the video the model imagines shows the instructed task being
done, on three robots (single-arm DROID, bimanual YAM and SO-101). Every model starts from a
single first frame, the instruction and the robot's real starting pose, and predicts
12.6\,s of video with no ground truth after the first frame. A vision-language judge
(GPT-6 Astra) watches each predicted video and counts it as following the instruction only if
the right object is acted on, it goes to the right place and the action is correct (protocol
and sampler settings in Appendix~\ref{app:videoeval}).

\paragraph{DROID.} We build each first frame from the first frame of a held-out DROID episode.
We remove the small objects on the table, render new objects of various colours, sizes and
positions at the calibrated camera poses, and insert them into the real image with an image
model. The added objects include look-alikes that test how robustly each model follows the
prompt.

On 35 prompts and 104 rollouts per model, the predicted videos of
\praxis{} fine-tuned on DROID followed the instruction 52.9\% [38.6, 67.1] of the time, against 48.6\% for FLUX~3 Action DROID~%
\citep{flux3action}, 42.1\% for DreamZero-DROID~\citep{dreamzero} and
22.9\% for Cosmos3-Nano-Policy-DROID (paired by prompt and seed:
$p = 0.61$, 0.22 and 0.0002), and 1.4\% for the OpenWAM-$\alpha$
Foundation checkpoint~\citep{openwam} (its Franka fine-tune scored 0).
\praxis{} scores highest. FLUX~3 Action and DreamZero-DROID are within noise of it at
this set size; Cosmos3-Nano and OpenWAM-$\alpha$ are significantly behind. The set is
small, and the comparison has two caveats:
\begin{itemize}
  \item FLUX~3 Action, DreamZero-DROID and Cosmos3-Nano also need a second exterior view, which
        \praxis{} does not use. We build it like the first: from the episode's real second
        exterior frame, with the same objects inserted by the same pipeline and checked by
        hand. The two views match closely but can differ in small details. With a black frame
        in that slot instead, the three models score 38.6\%, 26.4\% and
        23.6\%;
  \item a 12.6\,s rollout is too short to place more than one object, so we do not score
        counts: count prompts (28 of 104 rollouts) are scored on the
        target, the destination and the action, like the others.
\end{itemize}
\paragraph{Bimanual YAM.} We built two sets the same way: one on our own workcell
(886 rollouts), whose backgrounds only \praxis{} saw in training, and one on the
public MolmoAct2 rig (564 rollouts), whose backgrounds every model below saw.
Every model gets the three cameras it was trained on. Table~\ref{tab:yamvideo} gives the
instruction-following rate of each model on both sets.
\begin{table}[t]
  \centering\small
  \caption{Imagined-video instruction following on the bimanual YAM sets (\% of rollouts).
  MolmoAct2 rig: 564 rollouts, backgrounds seen by every model. Our workcell:
  886 rollouts, backgrounds seen only by \praxis{}.}
  \label{tab:yamvideo}
  \begin{tabular}{@{}lcc@{}}
    \toprule
    Model & MolmoAct2 rig & Our workcell \\
    \midrule
    \praxis{} mid-trained base & 55.2 [49.0, 61.6] & 48.0 \\
    \praxis{} YAM fine-tune (released, Section~\ref{sec:yam}) & 26.8 & 35.3 \\
    DreamZero-YAM & 14.7 & 0.7 \\
    Flex-$\pi$ & 0 & 0 \\
    \bottomrule
  \end{tabular}
\end{table}
The fine-tune aims at the right object almost as often as the base and succeeds
sooner, but its video degrades later in the clip, so it completes fewer tasks. Fine-tuning
likely specializes the model to the setup of its training data, while the mid-trained base
keeps more general video ability.

\paragraph{SO-101.} Both \praxis{} fine-tuned on SO-101 (Section~\ref{sec:so101}) and FLUX~3 Action SO-101 are trained
on public SO-101 community datasets from the LeRobot hub. We draw the first frames from 31 of these
datasets that FLUX~3 Action did not train on (49 episodes; the prompts reported here use
24 of them). All 49 episodes come from the validation and test splits
of their datasets, which no stage of \praxis{} trains on. Mid-training did train on other
episodes of these datasets, so \praxis{} has seen the same rigs and tables, but not these
episodes.
Each prompt names an object already in the real first frame
other than the one in the recorded task (45 prompts). \praxis{} follows them in
67.8\% [55.6, 78.9] of rollouts, against 17.8\% for FLUX~3
Action (paired $+$50.0 points, $p<$0.001). FLUX~3 Action's video
collapses in 65\% of clips once it conditions on its own frames. To check that FLUX~3 Action does not
fall behind only because these scenes are new to it, we also ran both models on 8
episodes from FLUX~3 Action's own training data. There FLUX~3 Action reaches 31.2\% and
\praxis{} 62.5\% ($p = 0.13$): the gap remains on scenes FLUX~3 Action was
trained on, although this control is small.

These rollouts make it possible to evaluate the policy in imagination. Given a task,
\praxis{} rolls out what it expects to happen, and a judge scores the imagined outcome
before the robot moves. Instruction following in imagination is a proxy for how well the
model understands the task. How it relates to real-world success still needs further study.
GR00T 2~\citep{gr00t2} does report that video-rollout success judged by a vision-language
model rises together with real-robot success as its pretraining human video grows.
\subsection{Evaluating the mid-training base model}
\label{sec:baseroll}
\begin{figure}[t]
  \centering
  \includegraphics{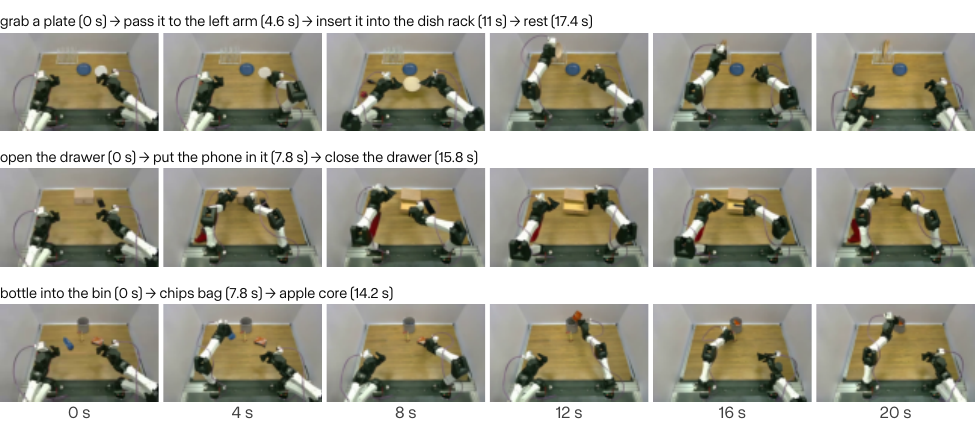}
  \caption{Long-horizon imagined rollouts of the mid-trained model on the bimanual YAM rig,
  before any embodiment fine-tune: scene view of the three generated views, from a single
  built first frame, with no robot and no actions. The instruction changes at the times given
  above each row. Shown for video quality, not task success.}
  \label{fig:longhorizon}
\end{figure}

The same imagined-rollout method also evaluates the mid-trained model before any embodiment
fine-tune. Without a robot and without actions, it can imagine a bimanual scene far beyond
the training window. From a single first frame it predicts all three camera views for about
20\,s. We also change the instruction during each rollout to see whether the video prediction
reacts to it (for example: pick up a plate, hand it to the other arm, insert it into a dish
rack, return to rest). We show such rollouts for video quality, not task success. Examples
include shelving a book, racking a dish, putting a phone in a drawer and closing it, folding a
T-shirt or a towel and handing a ball from one arm to the other before dropping it in a
basket. Their first frames are built scenes, not real episodes, and we report no metric for
them.
Figure~\ref{fig:longhorizon} shows three of them.

\subsection{Can the model score its own predictions?}
\label{sec:selfscore}
We ask whether the model's prediction of its own future also signals whether the task will
succeed. On an earlier, unreleased version of the model fine-tuned for the Franka arm, we
froze the weights and trained a small head on its representation of the next predicted chunk.
The head estimates the chance that the episode succeeds from that point, supervised only by
whole-episode outcomes, with no hand grading. On 272 real Franka episodes from
sessions and policies it never saw, the score separated successes from failures after four
chunks (about 6\,s) with an AUROC of 0.77 [0.70, 0.83], against
0.64 for elapsed time alone and 0.71 for the task and time together.
Averaged per policy, it ranked nine checkpoint and sampler combinations by their real success
rate with a Spearman correlation of 0.79, though the interval is wide
[0.19, 1.00]. This is early evidence. The head does not yet read the instruction,
so a clean pick-and-place gets the same score whether or not it was the right task. It points
to the direction we care about most: a model that uses its imagined future to score and then
improve its own actions. We are working toward such a self-improving world action model.

\section{Mid-training compute scaling}
\label{sec:scaling}
\label{sec:midscale}

\begin{figure}[t]
  \centering
  \includegraphics{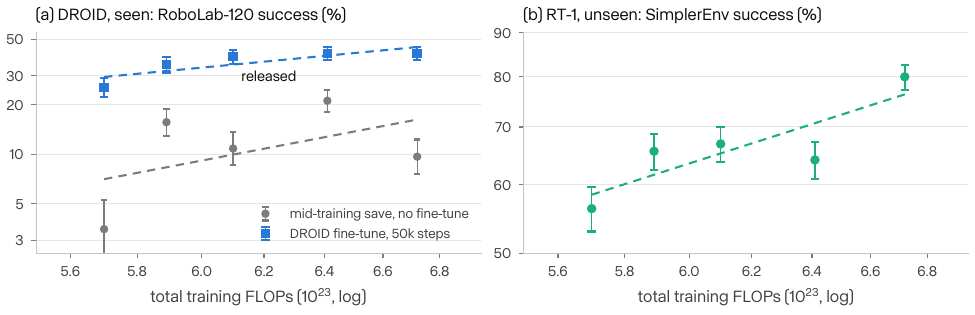}
  \caption{Closed-loop evaluations of mid-training checkpoints against the total training
  compute spent to reach them, video pretraining included. (a) DROID, an embodiment in the
  mid-training data: five mid-training saves without a fine-tune (grey) and the 50k-step DROID
  fine-tune of each (blue; the third is the released checkpoint), RoboLab-120
  with 5 trials per task (600 episodes each), one sampler setting for every point, 95\% Wilson
  intervals. (b) RT-1, to our knowledge never seen in pretraining or mid-training: 30k-step fine-tunes of five
  checkpoints, SimplerEnv Google robot visual matching, 864 episodes per point, 95\%
  intervals. Log-log axes; dashed lines are fitted trends over the five points of each series
  (grey: the saves without a fine-tune; blue and green: the fine-tunes), a guide rather than a
  law. Compute is model FLOPs counted by the trainer: active parameters (MoE at the 9 active of
  129 experts), dense attention for video pretraining, and the executed block-sparse attention
  tiles for chunk-causal mid-training.
 }
  \label{fig:midscale}
\end{figure}

We expect more mid-training compute to give fine-tuning a stronger base model. We test this
on two robots. The Franka arm is in our DROID mid-training data; the Google robot of RT-1 was
to our knowledge seen by no pretraining or mid-training stage. Each point in Figure~\ref{fig:midscale} is one
checkpoint of the same action mid-training run, placed at the total training compute spent
to reach it, video pretraining included. Later checkpoints have more training compute; the
mix also gained sources during the run, so the axis does not separate compute from data.

\paragraph{Seen embodiment (DROID).} We fine-tuned five checkpoints of the action
mid-training run on DROID with the same schedule. They are the same five as for RT-1 below,
and the last is the save the released base checkpoint comes from. With one sampler setting
for every point, the first three rose on RoboLab-120, 25.5\%, 35.2\%
and 39.2\%, and the fourth and fifth both scored 41.2\%. A fine-tune of
a further save between the fourth and fifth, not plotted, scored 38.7\%, so the
later fine-tunes are within noise of each other (95\% intervals of about $\pm$4 points). The comparison is not fully like-for-like. The earliest
fine-tune also used an older camera layout and trained on whole episodes, and part of its
lower score may come from those differences. Without a fine-tune, the mid-training
checkpoints did not improve steadily in simulation.

\subsection{Unseen embodiment (RT-1)}
\label{sec:rt1scale}
RT-1 appears in no pretraining or mid-training round, so fine-tunes from successive
mid-training checkpoints test whether more mid-training also helps a new embodiment. We fine-tuned five mid-training checkpoints on RT-1 with one recipe, 30k steps
each (Section~\ref{sec:rt1}), and scored them on SimplerEnv's visual-matching grid. Success
rose from 56.3\% at the earliest checkpoint to 80.0\% at the latest,
though not at every step; the three in between scored 65.6, 66.9 and
64.1\% (Figure~\ref{fig:midscale}b).
Each point is the mean over the four tasks of 864 episodes, with its 95\% interval.
The dashed line in Figure~\ref{fig:midscale}b is a least-squares trend in log-log space, a
guide rather than a law. All five points use the same fine-tuning recipe and the same
evaluation: weight averaging over the second half of the saves, the sampler of
Section~\ref{sec:rt1} and its binary gripper, sampler seed 0. The same fine-tune from the
pretrained backbone, before any mid-training, scores 41.0\%. The improvement is not
monotonic. The three middle checkpoints sit within a few points of each other. The last
checkpoint, the save the released base checkpoint comes from, is 15.9 points above
the fourth and 13.1 above the best of the middle three. A robot absent from every
training stage still gains from more mid-training compute. This suggests that mid-training
improves the backbone itself, not only its fit to the embodiments it saw.

Both embodiments show a trend of closed-loop improvement with mid-training compute. Five
checkpoints of one run do not pin down its form; the fitted lines are a guide, and the exact
relationship needs further study. Section~\ref{sec:offscale} reports offline measurements of
the same DROID fine-tunes, and the controlled study of pretraining video on a dense
predecessor of our backbone that informed our decision to start from the video-pretrained
checkpoint.

\paragraph{Zero point (no mid-training).} A fine-tune without mid-training scores well below
the series.
On RT-1, a fine-tune taken straight from the pretrained backbone is 21.6 points
behind the mid-trained initialization on SimplerEnv, at the 5,000-step checkpoint of a
10k-step fine-tune (Section~\ref{sec:rt1}). With the full recipe of
Figure~\ref{fig:midscale}b, 30k steps, it reaches 41.0\%, against 56.3\%
for the earliest mid-training checkpoint and 80.0\% for the latest. Offline, the same holds on our bimanual proxy
(Table~\ref{tab:ablations}).

\section{Acting in real time}
\label{sec:serving}

\subsection{Few-step joint sampling}

At inference, the video and the actions of the new chunk start from noise and are
integrated together with Euler steps. Both streams use the same time $t$ at every step, on
a grid from $t=1$ to $0$ that can be warped by the same $\mathrm{Shift}_s$ as in training
($s=1$ is no warp; the settings are per robot, below). Classifier-free guidance is
\emph{text-only}. The unconditional pass replaces only the instruction with a blank caption
and keeps the video history, the actions and the pose. Its scale is set separately for the
two streams,
\begin{equation}
  \hat v^{s} = v^{s}_{\varnothing} + w_s \big(v^{s}_{c} - v^{s}_{\varnothing}\big),
  \qquad s \in \{\text{video}, \text{action}\}.
\end{equation}

\paragraph{Fewer steps are better.}
Each denoising step is a full pass of the backbone and the expert, so fewer steps cut the
latency of every call. Latency matters for closed-loop control, where the robot acts on the
answer, and for real-time chunking, where a call must return within one stride. In
closed-loop simulation two Euler steps scored at least as high as 4, 8 and 20, and
offline the bimanual endpoint error was lowest at two of one to four steps.
We hypothesize that control needs the coarse structure of
the imagined future more than its fine detail. In diffusion models, the high-noise steps set
the global layout and content of a sample and the low-noise steps add imperceptible
detail~\citep{choi2022perception}. With two steps and the released grid shift of 12.5, the
network is evaluated only at $t = 1$ and $t \approx 0.93$, both at high noise, and the last
Euler step jumps straight to the clean sample. The sampler thus spends its compute where
the structure of the future is decided and skips the regime that refines detail. More steps
add that refinement without better actions in our tests. We have not tested this
explanation directly.
The guidance and the grid are tuned per robot, and the released configurations differ:
\begin{itemize}
  \item \textbf{Single-arm DROID checkpoint.} 2 Euler steps, video guidance 4, no action
        guidance, grid shift 12.5, one context chunk; chunked execution by default, with
        real-time chunking as an opt-in schedule. We chose these settings by a step-wise
        search in simulation (Section~\ref{sec:guidance}). The release also includes an
        alternative recipe with no guidance, grid shift 8 and three context chunks.
  \item \textbf{Bimanual YAM checkpoint.} 2 Euler steps, no guidance, an unshifted grid, one
        context chunk; chunked execution by default, with real-time chunking (below) as an
        opt-in schedule. On the YAM station video guidance did
        not raise success and made the motion less smooth.
\end{itemize}
Before the search, our single-arm default was action guidance 3, no video guidance and an
unshifted grid. No guidance at a grid shift of 8 scored higher than it in
simulation. On the
real robot the two tied in the same session (22 vs 23 of 50).

\subsection{Choosing the guidance}
\label{sec:guidance}

\begin{figure}[t]
  \centering
  \includegraphics{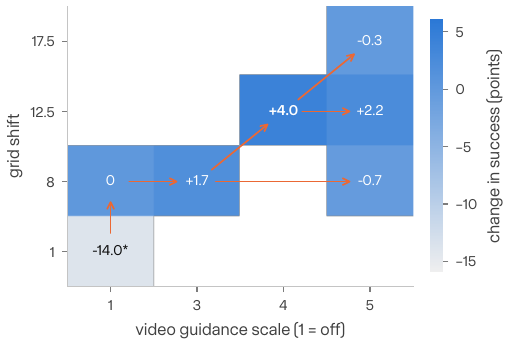}
  \caption{Change in closed-loop success of the single-arm DROID checkpoint over video
  guidance and grid shift, in percentage points from the starting setting (video guidance 1,
  shift 8; action guidance 1, 2 steps, 600 simulated episodes per setting, the same episodes
  for every setting). Arrows follow the step-wise search; blank cells were not run; bold is the
  shipped setting. $^*$Earlier image path.}
  \label{fig:guidancemap}
\end{figure}

The video guidance scale sets how strongly the predicted video follows the instruction (1
turns it off). The grid shift warps the time grid of the two denoising steps, and a larger
shift leaves more of the denoising to the second step. The two knobs interact
(Figure~\ref{fig:guidancemap}). A larger shift moves the second network evaluation (the first is always at $t=1$) toward high
noise, where the layout of the imagined future is set. Guidance pushes that future to follow
the instruction more strongly. Each helps up to a point, and too much of either scores lower.
At shift 8, guidance 3 beats guidance 5, and at guidance 5, shift 12.5 beats shift 17.5. The
best point we measured pairs moderate guidance (4) with a large shift (12.5). We set both
knobs for the DROID checkpoint with a step-wise search on a fixed set of simulated tasks,
and compared the released setting with others on a second
simulation benchmark (Section~\ref{sec:molmospaces}) and on the real robot
(Section~\ref{sec:realrobot}).
The search started from no video guidance at shift 8. Each step moved from the best point
so far toward more video guidance, more shift or both, under rules fixed before each result.
Adding video guidance (scale 3) raised the success rate. Raising video guidance and shift
together (scale 4, shift 12.5) raised it again, to the best point we measured. Pushing either
knob further scored lower, so we stopped and ship scale 4 with shift 12.5 and 2 steps.
Several neighbours of the shipped point are within noise of it. The same setting with the
two guidance passes run in parallel instead of one after the other scored 2.0 points
lower. The search is single-arm only. Video and actions share one shift
in the shipped setting. The two split-shift settings we tried did
not beat it, and a fuller search over separate shifts is future work.

\subsection{The released server}

We release one serving path, the one we use (Table~\ref{tab:latency}).
\begin{itemize}
  \item \textbf{Request.} The robot client sends the instruction, the current camera frames
        and the robot state over one WebSocket, in Positronic's protocol. The server keeps
        the camera history of the session.
  \item \textbf{Response.} The server encodes the history as clean context and samples the
        next chunk. It returns 24 absolute end-effector and gripper targets at 15\,Hz, or
        1.6\,s of motion. The first call of a context window returns 21 instead, because the
        first of its six latent frames covers only the current frame, not four.
  \item \textbf{Schedules.} Under \emph{chunked} execution the robot executes the whole
        chunk and then calls again. By default the client streams each observation to the
        server as it is sampled. The robot still plays each chunk after the previous one, so
        it still pauses between chunks, and the actions equal those of a call that sends the
        whole history at once. Under
        \emph{real-time chunking} (below) the robot keeps
        moving while the next chunk is computed. The robot never stops as long as a call
        returns within the time it still has to execute (0.8\,s at a stride of 12
        rows, 0.6\,s for the shorter first chunk after a start).
  \item \textbf{Gripper.} Our SimplerEnv client (not part of the release) binarizes the gripper
        target with hysteresis
        (close above 0.5, reopen below 0.3), so a grasp survives brief dips of the target.
        On SimplerEnv this added 2.7 points ($p = 0.007$, Section~\ref{sec:rt1}).
\end{itemize}
At the released settings of the single-arm checkpoint, video guidance doubles the backbone
passes, which run one after the other. The bimanual checkpoint runs without guidance, on
three camera views. Two serving optimizations are on by default and leave the actions
bit-identical. The server skips the last video-decoder pass, whose output the actions do not
read. When the observations are streamed, it also encodes each one as it arrives and starts
the backbone's work for the next call before the request, since the backbone does not read
the actions or the current pose (Section~\ref{sec:cc}). A streamed call then takes
{144\ms} (single arm) and {176\ms} (bimanual) round trip, about a tenth of
the 1.6\,s of motion it returns. A real-time-chunking call takes about as long
({146\ms} and {165\ms}). A call that sends the whole history at once takes
{286\ms} and {380\ms} (Table~\ref{tab:latency}).
We have since changed the default schedule to \texttt{periodic\_chunked}, the streamed chunked
call. At the initial release it was \texttt{chunked},
the whole-history call, which remains available. On the same code the switch cuts the round
trip from 286 to {144\ms} (single arm) and from 380 to
{176\ms} (bimanual), and for the same observations it returns the same actions. The
closed-loop results in this paper predate the switch: RoboLab-120, MolmoSpaces and the
real-Franka sessions used \texttt{chunked}, and the comparison with a frontier LLM agent (Section~\ref{sec:astra})
used real-time chunking. On a real robot the switch only shortens the pause between chunks.

\begin{table}[t]
  \centering\small
  \caption{Policy-call latency of the released server on one H100 (warm calls, round trip at
  a robot client on the same machine, p50 / p95). With streamed observations, the server
  encodes each observation as it arrives and starts the backbone passes for a call when the
  last row of its window arrives, one row before the request. Released checkpoints at
  their released settings (single arm: video guidance 4; bimanual: no guidance; 2 steps, one
  context chunk). Both optimizations are on by default and leave the actions bit-identical.
  The overlapped backbone needs the streamed observations, so a call that sends the whole
  history at once gets the skipped decoder pass alone.}
  \label{tab:latency}
  \begin{tabular}{@{}llcc@{}}
    \toprule
    Schedule & Serving optimizations & Single arm & Bimanual \\
    \midrule
    Chunked, streamed (default) & skip last video decoder + overlapped backbone & {144 / 148\ms} & {176 / 184\ms} \\
    Chunked, whole history per call & skip last video decoder & {286 / 292\ms} & {380 / 415\ms} \\
    \quad initial release default (blog)$^{\dagger}$ & skip last video decoder & {552\ms} & {575\ms} \\
    \midrule
    Real-time chunking (opt-in) & none & {324 / 326\ms} & {355 / 362\ms} \\
     & skip last video decoder & {235 / 241\ms} & {289 / 295\ms} \\
     & + overlapped backbone (default) & {146 / 148\ms} & {165 / 172\ms} \\
    \bottomrule
  \end{tabular}

  \vspace{2pt}
  \raggedright\footnotesize
  Our serving code; the streamed row sets
  \texttt{schedule=periodic\_chunked} (now the default), and the whole-history
  rows \texttt{schedule=chunked}. For all rows except $^{\dagger}$, a Positronic 0.4.4
  client replays a recorded episode in real time, 103--120 warm calls per session.
  Numbers vary by about $\pm${15\ms} across H100 containers; reruns agree within
  {2\ms}.
  $^{\dagger}$The \texttt{chunked} default of the initial release, as quoted in our blog post:
  release-day code, before later serving optimizations, p50 round trip on one H100, Positronic
  0.4.4 client over loopback.
\end{table}

\subsection{Real-time chunking}
\label{sec:rtc}

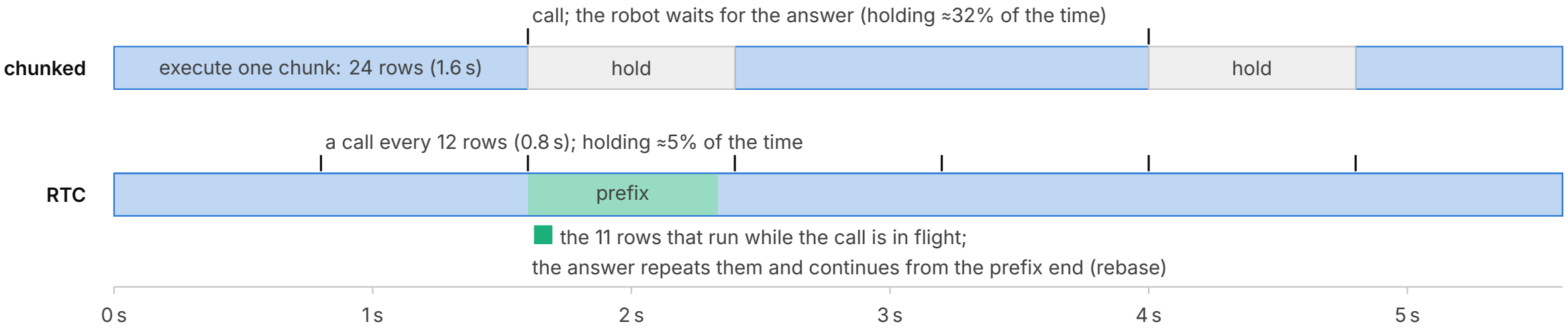
\begin{figure}[t]
  \centering
  \begin{tikzpicture}[
    font=\sffamily\sansmath\scriptsize, text=pxsec,
    >={Stealth[length=3.5pt,width=3pt]},
    run/.style={fill=pxblue!30, draw=pxblue, line width=0.4pt},
    hold/.style={fill=pxneutral, draw=pxaxis, line width=0.4pt},
    call/.style={draw=pxink, line width=0.6pt},
  ]
  \def\s{2.55}
  \def\h{0.42}
  \def\T{5.6}
  \draw[draw=pxaxis, line width=0.4pt] (0, -1.95) -- ({\T*\s}, -1.95);
  \foreach \t in {0,...,5} {
    \draw[draw=pxaxis, line width=0.4pt] ({\t*\s}, -1.95) -- ++(0, -0.07);
    \node[anchor=north] at ({\t*\s}, -2.03) {\t\,s};
  }
  \node[anchor=east, text=pxink, align=right] at (-0.15, 0.21) {\textbf{chunked}};
  \foreach \a/\b in {0/1.6, 2.4/4.0, 4.8/5.6} { \draw[run] ({\a*\s}, 0) rectangle ({\b*\s}, \h); }
  \node at ({0.8*\s}, {\h/2}) {execute one chunk: 24 rows (1.6\,s)};
  \foreach \a/\b in {1.6/2.4, 4.0/4.8} {
    \draw[hold] ({\a*\s}, 0) rectangle ({\b*\s}, \h);
    \node at ({(\a+\b)/2*\s}, {\h/2}) {hold};
    \draw[call] ({\a*\s}, {\h+0.02}) -- ++(0, 0.16);
  }
  \node[anchor=south west, inner sep=1pt] at ({1.6*\s}, {\h+0.16})
    {call; the robot waits for the answer (holding $\approx$32\% of the time)};
  \node[anchor=east, text=pxink, align=right] at (-0.15, -1.04) {\textbf{RTC}};
  \draw[run] (0, -1.25) rectangle ({\T*\s}, {-1.25+\h});
  \foreach \t in {0.8, 1.6, 2.4, 3.2, 4.0, 4.8} { \draw[call] ({\t*\s}, {-1.25+\h+0.02}) -- ++(0, 0.16); }
  \fill[pxaqua!45] ({1.6*\s}, -1.25) rectangle ({(1.6+11/15)*\s}, {-1.25+\h});
  \draw[run, fill=none] (0, -1.25) rectangle ({\T*\s}, {-1.25+\h});
  \node at ({(1.6+5.5/15)*\s}, {-1.25+\h/2}) {prefix};
  \node[anchor=north west, inner sep=1pt, align=left] at ({1.6*\s}, -1.3)
    {\textcolor{pxaqua}{$\blacksquare$} the 11 rows that run while the call is in flight;\\
    the answer repeats them and continues from the prefix end (rebase)};
  \node[anchor=south west, inner sep=1pt] at ({0.8*\s}, {-1.25+\h+0.16})
    {a call every 12 rows (0.8\,s); holding $\approx$5\% of the time};
\end{tikzpicture}

  \caption{Chunked execution versus real-time chunking (RTC) on the bimanual station, to
  scale at 15\,Hz. Chunked: the robot runs a whole chunk, calls and holds still until the
  answer arrives. RTC: the robot calls every 12 rows and keeps moving; the answer repeats
  the prefix that ran during the call and continues from its end.}
  \label{fig:rtc}
\end{figure}

\paragraph{Motivation.}
With plain chunked execution the robot runs a whole chunk, sends an observation and holds
still until the answer arrives (Figure~\ref{fig:rtc}). On our bimanual station, with an earlier server
(0.8--0.9\,s per call), that hold took about 32\% of the time; streaming the
observations shortens it (Section~\ref{sec:serving}) but does not remove it. Real-time chunking (RTC)~\citep{rtc} removes it.
\begin{itemize}
  \item The robot requests the next chunk partway through the current one (every 12 rows,
        0.8\,s) and keeps executing.
  \item It sends the \emph{prefix}: the rows of the current chunk that will run before the
        answer arrives.
  \item The answer repeats the prefix and continues with the model's plan.
\end{itemize}
We leave the model and the sampler unchanged. All the work is in the \emph{junction}
between the prefix and the new plan.

\paragraph{The junction problem.}
The model plans relative to the arm's \emph{measured} pose at the time of the call, but the
arm has moved on along the prefix by the time the new plan starts.
\begin{itemize}
  \item \textbf{Measured-pose anchoring.} Regressing the model's first new row on the
        call-time pose gives a slope of 1.02 ($R^2 =$ 0.82). The plan
        starts where the arm \emph{was}, not where it will be.
    \item \textbf{Crossfade oscillates.} The obvious fix blends from the old chunk into the new plan
        over a few rows. This creates a period-2 oscillation. With a 12-row stride and an
        11-row prefix, the next call arrives only one row into a six-row blend (blend
        weight $r \approx 0.19$). The robot's position then follows
        $x_{k+1} \approx r\,x_k + (1-r)\,x_{k-1}$. Its second root $-(1-r) \approx -0.81$
        makes each call partly undo the last.
    \item \textbf{Rebase fixes it.} We continue from the prefix end with the model's
        \emph{own motion} (its row differences). The resulting offset decays to zero over
        one chunk, the velocity fades in over six rows and targets are clamped to the
        arm's reach. This removes the measured-pose term, and the loop root drops to about
        0.
  \item \textbf{Inference-time inpainting} of the prefix~\citep{rtc}, best-of-$N$ and
        shifted noise helped little. Across seeds the model's row at the junction varies by
        only about {1\cm}, against a {4--7\cm} junction gap. The gap is a
        bias, not noise.
\end{itemize}

\paragraph{The released implementation.}
The released server implements real-time chunking over Positronic's periodic flow. The
client samples observations at 15\,Hz and sends each one. The server keeps the history,
predicts every 12 rows and applies the junction rule above: the offset decays over 24 rows,
the velocity fades in over 6, the grippers are faded over 16 rows from the committed plan,
and on the bimanual rig targets are clamped to each arm's reach. Real-time chunking is an
opt-in schedule; both released checkpoints run chunked execution by default. We recommend it
when the round trip is under 0.6\,s for a 1.6\,s chunk.

\paragraph{Results.}
\begin{itemize}
  \item \textbf{Motion.} On the bimanual station the arm reverses
        direction \emph{less} right after an answer than later in the chunk
        (0.57$\times$, against 1.50$\times$ for chunked execution and
        2.00$\times$ for the best earlier rule).
  \item \textbf{Throughput.} On the same station, time spent holding still falls about
        fivefold: from 32\% to 5\% in a session where each call took
        0.8--0.9\,s, and from 16\% to 3\% with a faster server at
        about 0.3\,s per call.
  \item \textbf{Released implementation.} We replay a recorded episode through the released
        server (Table~\ref{tab:latency} conditions) and measure the commands the client sends.
        With real-time chunking the largest step between two commands is {1.8--1.9\cm}
        (bimanual) and {2.6\cm} (single arm), the longest gap between commands is
        {73\ms}, and no gap exceeds {100\ms}. Chunked execution with
        whole-history calls leaves a seam
        at every chunk boundary: steps of up to {11--19\cm} and {31.6\cm}, gaps
        of up to {470\ms} and {381\ms}, and 23\% and
        19\% of the time in gaps over {100\ms}. The streamed default
        shortens the wait but keeps the seams: steps of up to {8.6--16.4\cm} and
        {31.6\cm}, gaps of up to {385\ms} and {322\ms}, and
        15\% and 12\% of the time in such gaps. Only real-time chunking
        removes the seams.
  \item \textbf{Task completion time.} On a five-object pick-and-place into a bag on a real
        bimanual station, real-time chunking succeeded slightly less often, though not
        significantly (24/30 against 28/30 for chunked execution, Fisher
        $p = 0.25$), and finished faster,
        with a median of 9.1\,s against 15.2\,s to success.
  \item \textbf{Sensitivity to delay.} In simulation, success with real-time chunking falls
        as the call delay grows: 21/24 at 0.33\,s, 12/24 at
        0.65\,s and 0/24 at 1.0\,s, against 23/24
        for chunked execution at zero delay.
  \item \textbf{Task success.} On pick-and-place tasks we find no significant difference in
        task success between rollouts with and without real-time chunking. In
        the 30-rollout session above it was not significantly different. Further research is needed
        to understand the effect of real-time chunking on more dynamic tasks.
\end{itemize}

\section{Training throughput}
\label{sec:systems}

Chunk-causal teacher forcing makes training expensive in three ways:
\begin{itemize}
  \item the clean copies roughly double the video sequence;
  \item the block-sparse mask is hard to run efficiently;
  \item the action expert adds a second network with its own attention pattern.
\end{itemize}
At the start of mid-training, running model FLOPs utilization (MFU) was 10.5\%
on 512 H100 GPUs, an inefficient use of our compute. We set out to raise it;
Table~\ref{tab:systems} lists the changes that mattered. Each was
measured in a paired A/B unless marked. All are meant to be numerically
neutral; some, such as the deferred all-reduce, change the order of summation.

\begin{table}[!t]
  \centering\small
  \caption{Training optimizations on the \praxis{} mid-training run, in the order they landed.
  Gain is throughput (tokens per second, or the inverse step time at fixed tokens per step)
  in a paired A/B on 64 H100 GPUs ($8 \times 8$, FSDP shard 64), except: $^a$\,before and
  after on the production run, where Gain is the ratio of MFU; $^b$\,16 GPUs ($2 \times 8$); $^c$\,32 GPUs ($4 \times 8$), two
  replicas. Totals are measured end to end, not products of the rows; MFU excludes the
  action expert's FLOPs.}
  \label{tab:systems}
  \begin{tabularx}{\linewidth}{@{}>{\raggedright\arraybackslash}p{1.8in}>{\raggedright\arraybackslash}X>{\raggedleft\arraybackslash\leavevmode}p{0.5in}@{}}
    \toprule
    Change & Why it helps & Gain \\
    \midrule
    \multicolumn{3}{@{}l}{\emph{Stage 1: video only}} \\
    Full-tile block masks with FlexAttention's FlashAttention backend
      & About 90\% of attended tiles are fully visible; marking them full lets the
        kernel skip the gather-heavy mask there.
      & 1.57$\times$ \\
    Pack pricing on the executed block-causal attention
      & Pricing attention correctly fills packs closer to the FLOPs cap, as the mask attends
        only 27--36\% of pairs.
      & 1.24$\times$$^a$ \\
    Per-block compilation with in-graph recompute on fused MoE gather/dispatch
      & Avoids expensive host syncs and recomputing MoE routing in the backward.
      & 1.12$\times$$^b$ \\
    Fused video-autoencoder encode kernel
      & Cuts the frozen encoder's kernel launches from thousands to a few dozen, dropping its
        host time from $\sim$1\,s to under 0.1\,s per step.
      & 1.05$\times$ \\
    \addlinespace
    \textbf{Stage 1 total} (MFU 10.5 $\to$ 17.8\%)
      & & \textbf{1.70$\times$}$^a$ \\
    \midrule
    \multicolumn{3}{@{}l}{\emph{Stage 2: with the action expert}} \\
    Pack-aware action expert (all action rows in one pre-compiled FlexAttention call)
      & Avoids per-row compute for action-expert attention, cutting the expert's time from
        $\sim$480 to 72\,ms per call.
      & 1.48$\times$ \\
    Memory optimizations: narrower tap gradients, host-side pack staging and earlier frees
      & Frees 8\,GiB per GPU for 1.5$\times$ larger batches per step, which
        raise MFU with fewer accumulation steps per weight update.
      & 1.10$\times$ \\
    Bucketed reduce-scatters, prefetched gathers and host-sync fixes
      & Bucketing and prefetch overlap communication with compute; removing host syncs and
        launch-queue stalls keeps the GPU fed.
      & 1.06$\times$ \\
    \addlinespace
    \textbf{Stage 2 total} (MFU 11.5 $\to$ 20.1\%)
      & & \textbf{1.74$\times$} \\
    \addlinespace
    Deferred replica all-reduce
      & One cross-replica average per weight update, not per step, removes a world-wide
        barrier; the update is unchanged up to summation order.
      & 1.06$\times$$^c$ \\
    \bottomrule
  \end{tabularx}
\end{table}

\paragraph{Trajectory.}
On the production run, MFU rose from 10.5\% to 17.8\% over
stage 1. The stage-1 rows of Table~\ref{tab:systems} multiply to more than this total,
for two reasons. First, we changed the structure of the attention mask during stage 1,
which cost about 3 points of MFU. Second, the rows were measured on different
setups. Peak performance also requires no graph breaks
and no recompiles after the warm-up step.
In stage 2, on 768 GPUs, the run reads about 15\% MFU. This is an undercount: the
action expert takes about an eighth of each step (0.9 of 6.9\,s) and its
FLOPs are not counted. At 64 GPUs, the A/Bs reach 20.1\% MFU after the stage-2 changes.
Late in stage 2, we chunked the dense FFN backward and dropped redundant copies of the
expert's backbone taps. This lowered peak memory by 4.7--7.0\,GiB per GPU, below
the 61.8\,GiB cap the runs were reaching. This was measured on a branch with an
experimental windowed video encode.

\paragraph{Sharding.}
We shard with a modified SimpleFSDP~\citep{simplefsdp}. Parameters are DTensors. The backbone
is sharded 64 ways and replicated across the rest of the world, 6 to 12 replicas as the run
moved between 384 and 768 GPUs. The backbone and the expert are separate sharding roots, and
custom communication-reordering passes give finer control of communication across blocks.
Compared to FSDP2, this reduced memory use by 5.7\,GB per rank and let us
increase the batch size further.

In the action stage, mid-training accumulated gradients over 10 and then
7 steps per weight update, up to the checkpoint our DROID release was
fine-tuned from. The later rounds used 20 and then 40 steps; the 40 ran
on 384 GPUs, which kept the tokens per weight update unchanged. There the deferred
replica all-reduce (Table~\ref{tab:systems}) helps. Gradients are still reduced
within each shard group at every step, but the all-reduce across replicas runs once per
accumulation window, so the cross-replica gradient traffic falls by about the accumulation
factor.

For the smaller fine-tuning runs, sharding within a node and replicating across nodes was
about 13\% faster than a flat 32-way shard.

\section{Quantization}
\label{sec:qat}

The released \praxis{} checkpoints train and serve in bfloat16. Each fits on one 80\,GB GPU
(54.4\,GB of policy weights). Lower precision is attractive for three reasons.
\begin{itemize}
  \item A policy call is latency-bound.
  \item An MoE backbone is memory-bound in its expert weights. The routed experts hold
        25.7B of the backbone's 26.9B parameters.
  \item Recent accelerators run 4-bit floating-point formats natively~\citep{mx,nvfp4}.
\end{itemize}
Rounding the weights adds a small error to every prediction, and in closed loop these
errors can add up over an episode. We therefore train with quantization in the
loop~\citep{llmqat}.

\paragraph{NVFP4 on the routed experts.}
We fine-tuned the released single-arm checkpoint for 5k more steps with
quantization-aware training, rounding the routed expert matrix multiplies to NVFP4~%
\citep{nvfp4}. The format uses E2M1 values in blocks of 16, E4M3 block scales and an FP32
global scale per expert matrix (weights) and per expert's rows in each dispatch chunk
(activations). Dense layers, the shared experts, the routers, the modulation, the action
expert, the autoencoder and the text encoder keep their checkpoint precision. We then ran
the same 600 RoboLab-120 episodes (120 tasks $\times$ 5 trials) on the quantized
checkpoint and on the same weights in bfloat16, at the released sampler settings. NVFP4
succeeds in 279/600 (46.5\%, [42.5, 50.5]) and bfloat16
in 287/600 (47.8\%). The two rates are close (McNemar $p =
0.50$, 51 vs 59 discordant episodes).

\paragraph{Real bimanual robot.} We repeated the test on the YAM station with a
5k-step quantization-aware fine-tune of the released bimanual checkpoint, the released
\texttt{praxis-1-yam-nvfp4} weights. The task is a five-object pick-and-place into a bag with chunked execution
(Table~\ref{tab:nvfp4}). The NVFP4 model succeeded in 26 of 30 rollouts,
against 28 of 30 for the bfloat16 checkpoint it was fine-tuned from
(Fisher $p = 0.67$). Grab quality was 2.73 against 2.40 out
of 3, and mean time to success 20.7 against 20.9\,s. None of these
differences is significant at 30 rollouts per arm.
\begin{table}[t]
  \centering\small
  \caption{bfloat16 against NVFP4 on the routed experts (quantization-aware fine-tunes,
  rounding emulated on H100). Successes / episodes with 95\% Wilson intervals.}
  \label{tab:nvfp4}
  \begin{tabular}{@{}llcc@{}}
    \toprule
    Checkpoint & Evaluation & bfloat16 & NVFP4 \\
    \midrule
    Single arm (DROID) & RoboLab-120, 600 episodes & 287/600 [43.9, 51.8] & 279/600 [42.5, 50.5] \\
    Bimanual YAM & real station, 30 rollouts & 28/30 [78.7, 98.2] & 26/30 [70.3, 94.7] \\
    \bottomrule
  \end{tabular}
\end{table}

\paragraph{Caveats.}
\begin{itemize}
  \item The results above use rounding emulated on H100 (quantize--dequantize). The released
        code also runs the routed experts in native NVFP4 on Blackwell GPUs (not on H100); we
        have not yet evaluated that path in closed loop. The NVFP4 checkpoints of
        Section~\ref{sec:conclusion} are on Hugging Face.
  \item Packed in NVFP4, the routed experts shrink from 51.3\,GB to
        14.4\,GB and the policy weights from 54.4\,GB to
        17.5\,GB. We have not yet measured the latency of the native path.
  \item On an earlier single-arm checkpoint, the same recipe was clearly lower than
        bfloat16 in our MuJoCo suite; it held on the two checkpoints of
        Table~\ref{tab:nvfp4}, so the result depends on the checkpoint.
  \item The four checkpoints of Section~\ref{sec:conclusion} without the \texttt{-nvfp4} suffix are
        bfloat16. Rounding them to
        NVFP4 directly would be post-training rounding, not the quantization-aware fine-tune
        measured here.
\end{itemize}

\section{Related work}
\label{sec:related}

\paragraph{Vision-language-action models.}
VLAs fine-tune a pretrained vision-language model to output robot actions, either as tokens~%
\citep{openvla} or through a flow-matching action head~\citep{pi0,pi05,gr00tn1}.
Knowledge insulation~\citep{knowledgeinsulation} shows that gradients from the action head
can erode the backbone's pretrained knowledge, so it blocks these gradients from reaching
the backbone. \praxis{} shares this
concern but makes the opposite trade. The action loss trains the video backbone through the
expert's cross-attention reads. The backbone never processes action tokens, keeps its
own video loss throughout, and is protected by a ramp when the expert is attached
(Section~\ref{sec:stages}).

\paragraph{Video models as policies.}
One family generates a video plan and recovers actions from it with an inverse dynamics
model~\citep{unipi}. Others pretrain on video generation and predict actions
from the same backbone~\citep{gr1,gr2}, or use synthetic video as training data~%
\citep{dreamgen}. Video Policy~\citep{videopolicy}, Video Prediction Policy~\citep{vpp} and mimic-video~\citep{mimicvideo}
condition an action decoder on the internal representations of a video model.
mimic-video pairs an internet-scale video model with a flow-matching action decoder, which
acts as an inverse dynamics model on video-space plans, and reports a 10$\times$ gain in
sample efficiency over VLAs. Conditioned on ground-truth video latents, its decoder reaches
near-perfect success, so the video model's representations suffice for decoding actions.
Our oracle-versus-deployment analysis follows mimic-video. We read actions off the true
future and off the imagined one, and measure how much of the error each contributes.

\paragraph{World action models.}
Joint models denoise or generate video and actions together~%
\citep{uva,uwm,cosmospolicy,genieenvisioner}.
Concurrent with this report, GR00T 2~\citep{gr00t2} places video, state and action tokens in
one 2B-parameter transformer initialized from Cosmos-Predict2.5-2B. It pretrains on about
403k hours of egocentric human video and on handheld-gripper and
teleoperation data, and improves real-robot reliability with real-world reinforcement
learning. A frontier agent calls it as a tool and can steer it with visual targets.
DreamZero~\citep{dreamzero} builds a
world action model on a pretrained video diffusion backbone and reports strong zero-shot
generalization and transfer from video-only demonstrations of humans and other robots.
Motubrain~\citep{motubrain} unifies policy, world model and inverse dynamics in one
three-stream Mixture-of-Transformers, with fewer steps, FP8 and real-time chunking at
inference. Motus2~\citep{motus2} serves policy, simulator and evaluator from shared weights
and scales its data from monocular to stereo egocentric video before robot trajectories.
DeVA~\citep{deva} is the closest to our architecture. It argues that a shared video-action
backbone makes policy adaptation harder, and uses separate video and action experts with
features transferred from several video layers. GR00T 2 takes the shared-backbone route, with
action tokens in the video sequence. Fast-WAM~\citep{fastwam} finds that video
co-training matters more than generating the future at inference. Like DeVA, \praxis{} keeps
a separate action expert that reads several depths of the video model. Unlike DeVA, \praxis{} uses no affordance or depth
supervision, and its backbone is
a 27B MoE model trained chunk-causally. Like Motus2, DreamZero and GR00T 2, it relies on human
video.
On Fast-WAM's question, our evidence differs in our setting. Running the backbone once and
then only the expert cost about 11 points on RoboLab-120, and reading actions off a
barely denoised video was CI-clear worse offline (Table~\ref{tab:ablations}).

\paragraph{Chunk-causal and autoregressive video diffusion.}
Diffusion Forcing~\citep{diffusionforcing} trains with independent per-token noise levels,
so that a model can roll out causally. CausVid~\citep{causvid}, Self-Forcing~%
\citep{selfforcing} and Resampling Forcing~\citep{resamplingforcing} turn bidirectional
video diffusion models into fast autoregressive generators, mostly by distillation. We
take a simpler route that suits a policy. We continue training a full-attention model with
\emph{chunk-causal teacher forcing}. Each chunk is denoised at its own noise level,
conditioned on clean ground-truth copies of earlier chunks. One forward pass trains every
context depth, and inference unrolls the same mask (Sections~\ref{sec:cc}
and~\ref{sec:masks}).

\paragraph{Action chunking and real-time execution.}
Predicting chunks of future actions~\citep{act,diffusionpolicy} reduces compounding error
but introduces pauses and discontinuities between chunks. Real-time chunking (RTC)~%
\citep{rtc} lets the robot keep executing while the next chunk is computed, by overlapping
computation with execution. The original
method inpaints the committed prefix at inference. Follow-ups condition on the prefix at
training time~\citep{rtctraining}, as GR00T 2 does for a world action model~\citep{gr00t2}, or
add action priors~\citep{actionpriorrtc}. Our serving-side variant leaves the model unchanged
and fixes the junction between chunks with a \emph{rebase} rule. We also analyze why the
naive crossfade rule oscillates (Section~\ref{sec:serving}).

\paragraph{Decoupled diffusion transformers and mixture-of-experts.}
DDT~\citep{ddt} splits a diffusion transformer into a condition encoder and a velocity
decoder. Our backbone follows this split, and the action expert is a second decoder on the
same encoder (Section~\ref{sec:expert}). Sparse MoE layers~%
\citep{moe_shazeer,switch,deepseekmoe,deepseekv3} scale parameters at a fixed per-token
cost, and auxiliary-loss-free balancing~\citep{auxfreelb} steers routing with a per-expert
bias. Mixture-of-Transformers~\citep{mot} uses separate weights per modality, and DiT-MoE~%
\citep{ditmoe} scales diffusion transformers with MoE. \praxis{} uses such a sparse model as
a policy backbone (Sections~\ref{sec:base} and~\ref{sec:systems}).

\paragraph{Egocentric human video.}
Large egocentric datasets~\citep{ego4d,egoexo4d,egodex}, and the Human-1M collection behind
GR00T 2~\citep{gr00t2}, record skilled human hand-object
interaction from a viewpoint close to a robot's head or wrist camera. \praxis{} uses
tens of thousands of hours of egocentric video during mid-training, with and without 3-D hand-pose targets
(Section~\ref{sec:ego}).

\paragraph{Evaluation.}
On SimplerEnv~\citep{simplerenv}, the Google-robot visual-matching average has been
reported since CogACT~\citep{cogact}. The strongest entries are VLAs~\citep{hvla,xiaomir0}.
The strongest built on video or world models are World Tokens~\citep{worldtokens}, which adds
a video-prediction objective at training time only, and VideoVLA~\citep{videovla}, which
denoises video and actions jointly (Section~\ref{sec:rt1}). FLUX~3 Action~%
\citep{flux3action} is our main world action baseline (Section~\ref{sec:results}). Black
Forest Labs reported it in September 2026 as a new RoboLab-120 state of the art.

\section{Limitations}
\label{sec:limitations}

\paragraph{Look-alike objects.}
The most common real-robot failure is reaching for an object that looks like the target,
often one of the same colour.
\begin{itemize}
    \item \textbf{The error is in the video.} The wrong choice is usually already visible in
        the predicted video (17 of 20 inspected cases). The arm then carries out the
        plan it imagined, so the error starts in which future the video model predicts rather
        than in the action expert. This is consistent with Section~\ref{sec:offactions}, where
        most action error comes from the imagined future.
  \item \textbf{Likely cause.} Training instructions name an attribute much more
        often than benchmark prompts do (about 40\% vs 12\%). The policy learned
        to rely on adjectives, and vague prompts cost about 19 points on RoboLab.
        When the instruction alone does not single out the target, the model must choose
        among the plausible objects in the scene, and it can pick a look-alike.
  \item \textbf{Mitigations.} Our current mitigation is paraphrase mixing with attribute
        dropout. An auxiliary grounding loss from a vision-language model had no effect
        above noise.
\end{itemize}

\paragraph{The world model limits the policy.}
Most deployment error is a fixed bias inherited from the sampled future
(Section~\ref{sec:offline}). In our scaling study, more pretraining hours did not shrink
this gap at the scale we tested. Mid-training on embodied video (robot, egocentric-human
and general video, Section~\ref{sec:training}) is our main candidate for closing it, but we have not yet shown a scaling law for deployment error.

\paragraph{Grasping, release and multi-step tasks.}
On the battery of an earlier bimanual fine-tune, single-item
pick-and-place works reliably, including on unseen items. Failures concentrate in three
cases:
\begin{itemize}
  \item grasping flat, thick or round items;
  \item releasing bulky ones;
  \item re-grasping after a miss.
\end{itemize}
Multi-step tasks succeed with one instruction per step (3/3) but not from a
single instruction (0/2). In the latter case, the model must track which steps
are done and advance to the next unprompted. One way forward is to pair the model with a
language or vision-language model that chains the steps of a long task
(Appendix~\ref{app:brain}).

\paragraph{Latency and rig sensitivity.}
Served remotely, a chunked call can take about a second end to end, so the arm waits between
chunks unless real-time chunking is used. On one H100, a call takes
0.14--0.18\,s round trip by default or with real-time chunking, and
0.29--0.38\,s when the client sends the whole history with each call
(Table~\ref{tab:latency}), inside the 0.6--0.8\,s real-time-chunking budget at a
stride of 12 rows (0.6\,s for the first chunk after a start). A slower network or
GPU narrows that margin. Success also depends on the station, in particular on camera
placement and on the arm's control law: one camera-side change moved success from
29/35 to 2/15.

\paragraph{Evaluation scale.}
Our development rounds on the real robot use 5 episodes per task, and several of our comparisons rest on a single
round. Intervals are wide, and we report them. Our RoboLab-120 numbers use 5 trials per
task. The official protocol uses 10, and we mark the results that follow it as official
(Section~\ref{sec:robolab}).

\paragraph{Small datasets.}
A full fine-tune overfits a small dataset early. On RT-1, the held-out action loss
reaches its minimum after about 27 passes, against 43--47 on DROID.
The policy still opens the drawer far less often than the best published models
(35\%).

\paragraph{Sim-to-real.}
Improvements in simulation (a larger grid shift; RL fine-tuning in simulation, not
reported here) have not reliably transferred to real robots.

\section{Future work}
\label{sec:future}

We will keep exploring world action models and more general policies by pairing \praxis{} with
language and vision-language models that plan long, multi-step tasks. Appendix~\ref{app:brain}
reports preliminary tests of \praxis{} as the controller of a slower planner. We will also
keep investing in policy evaluation and in self-improving world action models
(Section~\ref{sec:selfscore}). We plan to deploy the policy with more partners on real tasks.

\section{Conclusion and release}
\label{sec:conclusion}

\praxis{} turns a large video foundation model into a robot policy in three training steps,
and fine-tunes from later mid-training checkpoints tend to score higher in closed-loop
simulation. The three steps:
\begin{itemize}
  \item convert it to chunk-causal attention;
  \item train it on embodied video;
    \item attach a small expert that reads its internal layers while it imagines the future.
\end{itemize}
The oracle-versus-deployment analysis gives a simple rule for what to do next. The action
readout is already close to the accuracy of the true future, so the next gains will come
from better video prediction.

\paragraph{What we release.}
We release four checkpoints on Hugging Face under the Apache 2.0 license, together with the
code to run, serve, simulate and fine-tune them (\url{https://github.com/runwayml/praxis-1-oss}).
\begin{itemize}
  \item \textbf{Weights.}
        \begin{itemize}
          \item \praxis{} fine-tuned on DROID: the single-arm checkpoint for a DROID-style
                Franka rig with an exterior and a wrist camera (Section~\ref{sec:posttrain});
                \url{https://huggingface.co/runwayml/praxis-1-droid}.
          \item \praxis{} fine-tuned on the bimanual YAM station: two arms, a top camera and
                two wrist cameras (Section~\ref{sec:yam});
                \url{https://huggingface.co/runwayml/praxis-1-yam}.
          \item The mid-trained base model, with the shared action expert but no per-robot action
                projections, the starting point for a
                fine-tune on a new robot. Our RT-1 fine-tune (Section~\ref{sec:rt1}) starts
                from it; \url{https://huggingface.co/runwayml/praxis-1-base}.
          \item \praxis{} fine-tuned on the low-cost SO-100 / SO-101 arm: one scene camera and an
                optional wrist camera (Section~\ref{sec:so101});
                \url{https://huggingface.co/runwayml/praxis-1-so101}.
        \end{itemize}
        Each of the three fine-tuned checkpoints also has an NVFP4 version, with
        quantization-aware training of the routed experts (Section~\ref{sec:qat}), under the same
        name with the suffix \texttt{-nvfp4}.
        Each checkpoint is about 54\,GB in bfloat16 and runs on one 80\,GB GPU.
  \item \textbf{Code.} A standalone PyTorch implementation of the policy, with the video
        backbone, action expert, sampler, robot input and output, and a pipeline API. On one
        H100 it reproduces the original implementation bit for bit, except for the
        autoencoder, which uses a different encoder kernel.
  \item \textbf{A policy server} that speaks a public robot-client WebSocket protocol, with a
        Docker image, a cloud deployment recipe and real-time chunking.
  \item \textbf{MuJoCo simulations} of the DROID rig and of the bimanual YAM rig, with fixed
        evaluation suites.
  \item \textbf{Fine-tuning code}, both full and LoRA.
\end{itemize}
The release depends on the public Wan2.2 autoencoder~\citep{wan22} and the public Qwen3.5-2B text
encoder, under their own licenses.

\bibliographystyle{plainnat}
\bibliography{refs}

\appendix
\section{The video backbone in detail}
\label{app:base}

This appendix details the video foundation model that \praxis{} starts from, summarized in
Section~\ref{sec:base}.

\subsection{Architecture}
\label{sec:basearch}

\paragraph{Latent space.}
Frames are encoded by the public Wan2.2 VAE~\citep{wan,wan22}, kept frozen. It compresses
4$\times$ in time and 16$\times$16 in space into 48 channels. Video is sampled at 24 frames
per second, so one second is six latent frames. The first frame is encoded on its own, and
an image is a one-frame clip. Pretraining resizes every image and clip to a pixel area of
at most 256$\times$256 and keeps the aspect ratio, so a square latent frame is a
16$\times$16 grid. Audio is encoded by a separate frozen stereo autoencoder at 49.152\,kHz
into 256 channels at 48 latent steps per second, i.e.\ eight audio tokens per latent video
frame.

\paragraph{Decoupled encoder and decoder.}
The denoiser follows DDT~\citep{ddt}. A condition encoder extracts a semantic condition
from the noisy input, and a velocity decoder predicts the velocity under that condition.
The encoder (14 blocks) works on 2$\times$2 patches of the latent grid, 64 tokens per
square latent frame. It reads the whole sequence: four learned register tokens~%
\citep{registers}, the caption, any clean reference inputs and the noised targets. The
decoder (6 blocks) works on the full latent grid, 256 tokens per square latent frame, and
holds only its own registers and the noised targets. The encoder output, upsampled
2$\times$2 and projected, modulates every decoder block token by token with a shift and a
scale, so most of the depth runs on a quarter of the tokens. Both towers have width
3072, pre-norm blocks with RMS normalization, grouped-query attention~\citep{gqa} with a
per-head sigmoid output gate~\citep{gatedattn} and RMS-normalized queries and keys~%
\citep{qknorm,qknorm22b}, and SwiGLU feed-forward layers~\citep{swiglu}
(Table~\ref{tab:base}). Attention is full and bidirectional within a sample. Samples
packed into one batch are kept apart by variable-length FlashAttention.

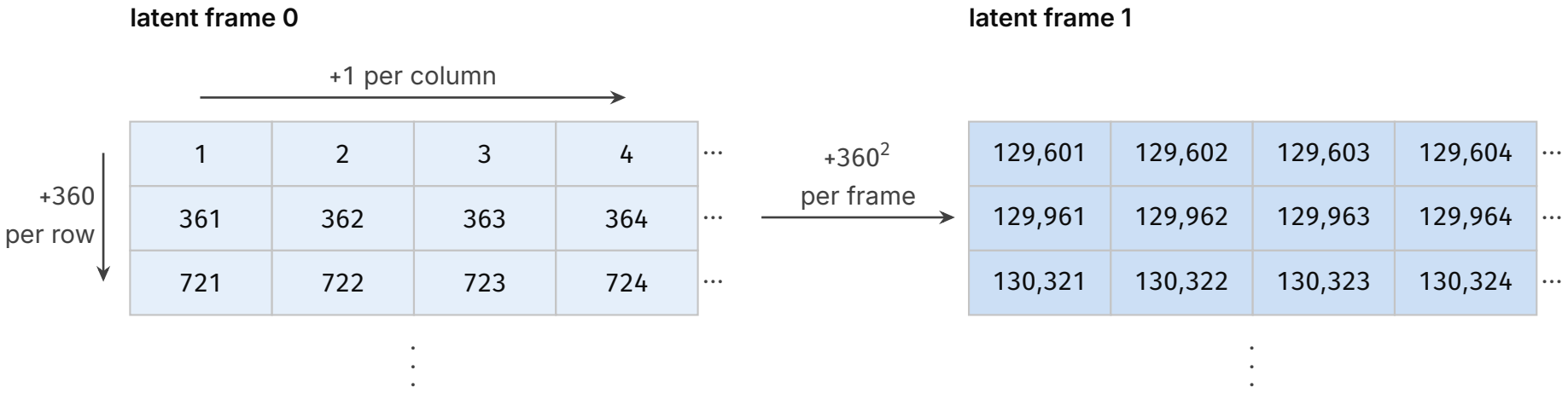
\begin{figure}[t]
  \centering
  \begin{tikzpicture}[
    font=\sffamily\sansmath\scriptsize, text=pxsec,
    >={Stealth[length=3.5pt,width=3pt]},
    cell/.style={draw=pxaxis, line width=0.4pt, minimum width=1.1cm, minimum height=0.5cm,
      inner sep=0pt, text=pxink, anchor=north west},
    ttl/.style={anchor=south west, inner sep=0pt, text=pxink, font=\sffamily\sansmath\scriptsize\bfseries},
    shiftarrow/.style={->, line width=0.5pt, draw=pxsec},
  ]
  \def\cw{1.1}\def\ch{0.5}\def\gap{2.1}
  \foreach \f/\base/\col in {0/1/12, 1/129601/24} {
    \pgfmathsetmacro{\x}{\f*(4*\cw+\gap)}
    \node[ttl] at (\x, 0.72) {latent frame \f};
    \foreach \r in {0,1,2} {
      \foreach \c in {0,1,2,3} {
        \node[cell, fill=pxblue!\col] at ({\x+\c*\cw}, {-\r*\ch})
          {\pgfmathprintnumber[int detect, 1000 sep={\mbox{,}}]{\the\numexpr\base+360*\r+\c\relax}};
      }
      \node[anchor=west, inner sep=1pt] at ({\x+4*\cw}, {-(\r+0.5)*\ch}) {\dots};
    }
    \node[anchor=north, inner sep=1pt] at ({\x+2*\cw}, {-3*\ch}) {$\vdots$};
  }
  \draw[shiftarrow] ({0.5*\cw}, 0.18) -- node[above, inner sep=1.5pt] {$+1$ per column} ({3.5*\cw}, 0.18);
  \draw[shiftarrow] (-0.2, {-0.5*\ch}) -- node[left, inner sep=1.5pt, align=right] {$+360$\\per row} (-0.2, {-2.5*\ch});
  \draw[shiftarrow] ({4*\cw+0.5}, {-1.5*\ch}) -- node[above, inner sep=1.5pt, align=center]
    {$+360^2$\\per frame} ({4*\cw+\gap-0.1}, {-1.5*\ch});
\end{tikzpicture}

  \caption{Shifted Index Rotary Embeddings (SIRE). Each token has one integer position;
  moving one column, one row or one latent frame adds a fixed shift. Shown for the top-left
  corner of two latent frames, before the random per-clip offset applied in training.}
  \label{fig:sire}
\end{figure}

\paragraph{Shifted Index Rotary Embeddings (SIRE).}
Instead of separate rotary~\citep{rope} indices for time, height and width, we use a
one-dimensional positional index. Each step along a dimension adds a fixed shift:
$+1$ for a new column, $+360$ for a new row and $+360^2$ for a new latent frame
(Figure~\ref{fig:sire}). The caption and each reference input get a frame-sized range of
their own. Audio tokens share the range of the video frame they accompany. In training,
each clip and its audio are shifted by one random offset, so the model cannot rely on
absolute positions. Mid-training keeps SIRE, with one shared offset for all references
and each clean copy at the positions of its noised twin (Section~\ref{sec:cc}).

\paragraph{Sparse mixture of experts.}
Our MoE follows the DeepSeek-V3 design~\citep{deepseekv3}. Seventeen of the twenty
feed-forward layers (all but the first two encoder blocks and the first decoder block) use
one shared expert and 128 fine-grained routed experts, with top-$k = 8$. We balance the
experts with auxiliary-loss-free balancing~\citep{auxfreelb} and a small sequence-level
balance loss.
\paragraph{Conditioning.}
The caption is encoded by a frozen vision-language model, Qwen3.5-2B~\citep{qwen35}, run
without its vision tower. The hidden states of its third-to-last layer for every caption
token, without truncation, pass through a two-layer MLP into the encoder sequence. The
decoder never sees text directly. For classifier-free guidance~\citep{cfg} the caption is
dropped in 5\% of the samples. The flow time $t$ enters as fixed random Fourier features
that set a per-token shift and scale of the noised input tokens of each tower. The encoder
blocks are not modulated by $t$; the decoder blocks are modulated by the encoder output.

\begin{figure}[t]
  \centering
  \includegraphics{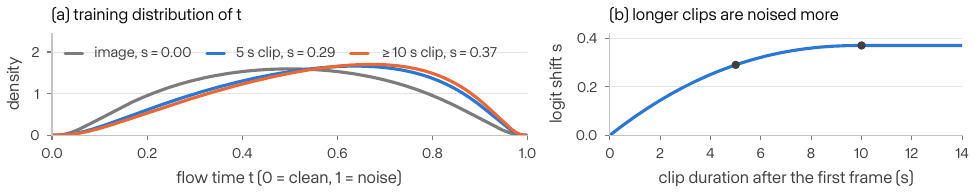}
  \caption{Training distribution of the flow time $t$ in the video foundation model. (a)
  The logit-normal density for an image and for clips of 5\,s and of 10\,s or more. (b) The
  logit shift grows with clip length and saturates at 10\,s. Images and audio are not
  shifted.}
  \label{fig:timesteps}
\end{figure}

\paragraph{Objective and timesteps.}
Training uses rectified flow~\citep{rectifiedflow,flowmatching} with the interpolation
$x_t = (1-t)\,x_0 + t\,\epsilon$ and the velocity target $v^\star = \epsilon - x_0$,
which \praxis{} keeps (Section~\ref{sec:objective}). The loss is the squared velocity
error averaged over the latent elements of each modality in the batch and summed over
image, video and audio with equal weights. Each sample draws one $t = \sigma(z + s)$ with
$z \sim \mathcal{N}(0,1)$, the logit-normal distribution of \citet{sd3}. For video the
logit shift grows with the clip length $d$ in seconds after the first frame,
$s = 0.37\,\big(1 - (1 - \min(d,10)/10)^{2.21}\big)$, so longer clips are trained at
higher noise (Figure~\ref{fig:timesteps}). Images and audio are not shifted. In joint
audio--video samples the two streams draw independent times 80\% of the time and share
one otherwise. Mid-training replaces this schedule with a per-chunk shifted-uniform one
(Section~\ref{sec:objective}).

\begin{table}[t]
  \centering\small
  \caption{The video foundation model as pretrained (the checkpoint \praxis{} starts
  from).}
  \label{tab:base}
  \begin{tabularx}{\linewidth}{@{}lX@{}}
    \toprule
    Latent space & frozen Wan2.2 VAE, 4$\times$16$\times$16, 48 channels; 24\,fps; pixel area
      $\le 256^2$ \\
    Towers & DDT encoder, 14 blocks on 2$\times$2 patches; decoder, 6 blocks on the full
      latent grid; width 3072; 4 registers each \\
    Attention & full within a sample; 24 query / 8 key-value heads of 128; per-head
      sigmoid gate; QK RMSNorm; rotary on 64 of 128 dimensions, base $2.6\times10^{7}$ \\
    Feed-forward & 17 MoE layers: 1 shared + 128 routed experts (hidden 1280), 8 routed
      per token, sigmoid router, gates $\times 2.5$; 3 dense layers (hidden 11{,}520) \\
    Balancing & per-expert bias, sign step $10^{-3}$ per update; sequence loss $10^{-4}$;
      no global auxiliary loss \\
    Conditioning & frozen Qwen3.5-2B, third-to-last layer; 5\% caption dropout; Fourier
      features of $t$ \\
    Objective & rectified flow, velocity target; logit-normal $t$ with a clip-length shift \\
    Parameters & 26.98B total, 2.92B active per token (encoder 18.96B, decoder 8.03B,
      routed experts 25.67B); the released \praxis{} backbone drops the audio projections:
      26.89B / 2.82B \\
    \midrule
    Optimizer & Muon (hidden matrices) + AdamW (the rest); LR $3\times10^{-4}$, 1k-step
      warm-up, constant; clip 1.0 \\
    \bottomrule
  \end{tabularx}
\end{table}

\subsection{Pretraining}
\label{sec:basetrain}

\paragraph{Tasks and data.}
One model is trained on twelve generation tasks: text to image, video, audio or video
with audio, and the same targets conditioned on up to three reference images, clips or
sounds (for example image-and-text-to-video). References enter the encoder as clean
latents. Reference and target are naturally co-occurring assets, such as two shots from
one source, so the model learns to generate from related visual or audio context rather than
from one fixed relationship such as a first frame. Single-shot and multi-shot
video clips run up to 20\,s, and text-to-audio clips up to 30\,s. Captions are written by
proprietary and open-weight vision-language models, at short and long lengths for images,
and relative to the references for the conditioned tasks. Data passes safety, resolution,
caption-quality and audio-quality filters. We remove clips with letterboxing or
pillarboxing, slow pans over stills and dissolve transitions, and exact and
embedding-based near-duplicates. The data sources and their mix are
proprietary.

\paragraph{The checkpoint \praxis{} starts from.}
\praxis{} starts from the final pretraining checkpoint, at the 256$\times$256 area and
with the positional index above. Mid-training loads its weights only, with a fresh
optimizer. It first continues on the pretraining task mix with chunk-causal teacher
forcing (Section~\ref{sec:cc}).

\paragraph{Quantization-aware training of attention.}
On the 27B base model, we continued training with MXFP8 quantize-dequantize of the attention inputs.
Within about 1k steps, the attention-quantization penalty on the flow-time loss fell from
+5.8\% to +0.2\%, and it stayed there for more than 10k further steps of this training.

\section{Architecture details}
\label{app:arch}

\begin{table}[ht]
  \centering\small
  \caption{\praxis{} dimensions (released single-arm checkpoint unless noted).}
  \label{tab:arch}
  \begin{tabularx}{\linewidth}{@{}lX@{}}
    \toprule
    \multicolumn{2}{@{}l}{\textbf{Video backbone}} \\
    Blocks & 14 encoder + 6 decoder (DDT condition encoder / velocity decoder~\citep{ddt}),
      width 3072 \\
    Attention & 24 query heads $\times$ 128, 8 key-value heads, sigmoid gate per head,
      RMS-normalized queries and keys \\
    Tokens & encoder: 2$\times$2 latent patches; decoder: full latent grid, noised chunks only \\
    Feed-forward & MoE: 1 shared + 128 routed experts, 8 routed active per token, expert
      hidden 1280; first 2 encoder blocks and first decoder block dense (hidden 11{,}520) \\
    Parameters & 26.9B total (encoder 18.9B, decoder 8.0B; routed experts 25.7B in 17 MoE
      layers); 2.82B active per token \\
    Text & frozen Qwen3.5-2B, third-to-last layer; 4 register tokens \\
    Autoencoder & frozen Wan2.2 VAE~\citep{wan,wan22}: 48 channels, 4$\times$16$\times$16
      compression \\
    Masks & chunk-causal teacher forcing (Section~\ref{sec:masks}); FlexAttention /
      FlashAttention backends \\
    \midrule
    \multicolumn{2}{@{}l}{\textbf{Action expert}} \\
    Layers & 16, alternating cross-attention (into the backbone) and self-attention \\
    Width / heads & 1024 / 16 $\times$ 64, GEGLU (hidden 4096), scale-only AdaLN on the action
      time \\
    Parameters & 314M (16 blocks 302M; projections and embeddings 12M) \\
    Taps & encoder blocks 0, 2, 4, 6, 7, 9, 11, 13; RMSNorm $\times$ one learned scale and one
      3072$\to$1024 projection, both shared by all taps \\
    Tokens per chunk & 1 boundary pose + 8 future + 6 action (4 rows each) \\
    Positions & rotary, from the backbone's position ids \\
    \midrule
    \multicolumn{2}{@{}l}{\textbf{Whole policy}} \\
    Parameters & 27.2B (backbone + expert; 54.4\,GB in bfloat16), 3.14B active per token \\
    Not counted & frozen text encoder (Qwen3.5-2B) and frozen VAE (705M) \\
    \midrule
    \multicolumn{2}{@{}l}{\textbf{Time and actions}} \\
    Chunk & 6 latent frames = 24 frames / action rows at 15\,Hz (first chunk of a window: 21) \\
    Training window & anchor frame + 4 chunks (93 frames) \\
    Single-arm action & 10-D: xyz + 6-D rotation (relative to the chunk-start pose) + gripper \\
    Bimanual action & 20-D (two arms) \\
    Normalization & position and gripper: 1st--99th percentile to $[-1, 1]$, clipped;
      rotation as is \\
    Cameras (release) & single arm: exterior + wrist, each a 224$\times$416 tile (224$\times$832
      canvas); bimanual: top + two wrists, three 256$\times$416 tiles (256$\times$1248) \\
    \midrule
    \multicolumn{2}{@{}l}{\textbf{Sampling (release defaults)}} \\
    Steps & 2 Euler steps, joint video + action \\
    Guidance, single arm & text-only; video scale 4, action scale 1 (off), grid shift 12.5;
      alternative: no guidance, grid shift 8, 3 context chunks \\
    Guidance, bimanual & none (both scales 1), unshifted grid; chunked execution by default,
      real-time chunking (a new plan every 12 rows) opt-in \\
    Context & 1 executed chunk \\
    \bottomrule
  \end{tabularx}
\end{table}

\paragraph{Parameter counts.}
A parameter is \emph{active} if one token passes through it: every
non-expert weight, the shared expert and 8 of the 128 routed experts of each MoE layer.
The frozen text encoder and VAE are excluded. The table gives three significant figures; the
text uses 27B, 2.8B and 314M. In mid-training the expert carries one input/output projection
pair per embodiment (18 pairs and about 4.5M parameters in the mix behind our DROID
release, Section~\ref{sec:actions}); the released single-arm expert has only the DROID pair.

\paragraph{Initialization and tests.} A zero-initialized action head would give every other
expert parameter exactly zero gradient at the first step; in a predecessor model, the step
at which the expert left that state varied from 0.5k to 21.5k. The
mask rules of Section~\ref{sec:masks} are implemented once per mask builder and
differentially tested against each other.

\section{Pose frames}
\label{app:frames}

DROID stores the end-effector pose at the bare Franka flange, in robot-base coordinates. On
157 frames from 8 random episodes, the stored pose matches the flange forward kinematics of
the recorded joints to 0.00\,mm and 0.000\textdegree, so the fine-tuned model's pose input
is the flange pose. The FR3 station and RoboLab report their poses at other tool
points (Table~\ref{tab:frames}). The server maps each pose to the flange before inference and
every target back. These frames share the flange's tool axis, so each mapping is a fixed
offset along that axis and a fixed turn about it. RoboLab poses are mapped to the FR3 hand
point on the client and to the flange on the server. At RoboLab's reset pose the round trip
is within 0.03\,mm and 0.000\textdegree{} of the flange. The server refuses any request whose
converted position is more than 5\,mm from the flange forward kinematics of its joint
angles. Dropping the client's mapping moves the position by 85.2\,mm and dropping the
server's by 103.4\,mm, so neither can pass silently. The check does not see a wrong turn
about the tool axis alone; the measured 0.000\textdegree{} rules that out at the reset pose.
The gripper is 0 for open and 1 for closed in both the training data and RoboLab.
\begin{table}[t]
  \centering\small
  \caption{Tool points relative to the Franka flange: offset along and turn about the
  flange's tool axis.}
  \label{tab:frames}
  \begin{tabular}{@{}lcc@{}}
    \toprule
    Frame & Offset & Turn \\
    \midrule
    DROID training data (the model's frame) & 0\,mm & 0\textdegree \\
    RoboLab end-effector frame & 18.17\,mm & $+90$\textdegree \\
    FR3 hand point (our FR3 station) & 103.4\,mm & $-45$\textdegree \\
    \bottomrule
  \end{tabular}
\end{table}

\section{Imagined-video evaluation protocol}
\label{app:videoeval}

\begin{itemize}
  \item \textbf{Scenes and prompts (DROID).} 8 scenes from 6 held-out DROID
        episodes and 35 instructions, each with 2--4 sampler seeds, for
        104 rollouts per model. The look-alikes differ from the target
        by colour, type, position or count. Count prompts are scored on the target, the destination
        and the action only, since no model completes two or more placements within 12.6\,s.
  \item \textbf{Scene construction.} The objects are rendered at the calibrated camera poses
        of each view and inserted by an image model. A scene is kept only if it passes automatic
        checks (geometry, colour, halo, consistency across views).
  \item \textbf{Bimanual YAM.} Two sets built the same way, with the top and both wrist views:
        56 scenes on 7 episodes of our workcell (262 prompts,
        886 rollouts) and 36 scenes on 8 public MolmoAct2 episodes
        (168 prompts, 564 rollouts). Each model gets the three cameras in its
        own training layout and the real starting joint state.
  \item \textbf{SO-101.} Real first frames without inserted objects: 49 episodes
        from 31 public datasets in neither model's fine-tuning data, with exterior
        and wrist views. New prompts name another object already in the frame. Each prompt was
        checked twice by the judge for a single, reachable target and destination, then by
        hand (45 prompts, 2 seeds).
  \item \textbf{Rollout.} Each model starts from the real first frame, the instruction and
        the real starting pose. It predicts 12.6\,s of video at 15\,fps, with no ground truth
        after the first frame. \praxis{} uses
        10 Euler steps per chunk here, text guidance 3 with a negative prompt, flow shift 8 and up
        to 4 chunks of context. The served sampler (2 steps) is tuned for actions and leaves the
        long video under-denoised. Each baseline runs its own native sampler (4 steps
        for FLUX~3 Action DROID and Cosmos3-Nano-Policy-DROID).
  \item \textbf{Judge.} A vision-language judge (GPT-6 Astra) scores each predicted video
        under a fixed rubric. A rollout counts as following the instruction only if the
        target object, the destination and the action are all correct. The judge sees 12
        evenly spaced frames and the last frame, each camera labelled, at the model's default
        temperature. The question names the target, the destination, the action and the
        look-alikes. Visual artifacts do not block success while the object and its place stay
        legible. On 80 rollouts of our YAM set labelled by hand (one labeller), the judge
        agrees with the human on full adherence in 94\% of cases
        ($\kappa=$0.87). The DROID set has no human labels. It is built with
        the same protocol as the YAM set (same scene generators, object catalogue and checks) and
        scored with the same rubric, adapted to its two views; its judge was checked against the
        earlier judge (102 of 104 rollouts agree).
  \item \textbf{Score.} The mean over prompts of the per-prompt share of rollouts that
        follow the instruction, with 95\% bootstrap intervals over prompts (10{,}000 resamples).
        Two models are compared on the same prompts and seeds with a sign-flip permutation test.
  \item \textbf{Baselines.} FLUX~3 Action DROID, DreamZero-DROID and Cosmos3-Nano-Policy-DROID
        at their own settings. All three expect a second exterior camera, so they receive the
        episode's real second exterior frame, recalibrated, with the same objects inserted by
        the same pipeline and checks.
\end{itemize}

\section{An instrument for any brain (preliminary)}
\label{app:brain}

Frontier LLM agents can drive robots directly, but slowly and at high cost
(Section~\ref{sec:astra}). \praxis{} follows short, concrete instructions and answers within a
chunk, so it can serve as the fast, steerable controller instead. A slower language model
helps where it is strong: breaking a long task into steps, chaining them, watching progress and
improving the prompts or visual markers that steer \praxis{} through its instruction and its
camera stream. Concurrent work, GR00T 2~\citep{gr00t2}, shows this division of labour
closed-loop on real robots. There a frontier agent calls the policy as a tool, repairs failures
with code-as-policy skills and can steer it with visual targets. Our tests are preliminary
probes of the released \praxis{} checkpoint, without steering-specific training, in RoboLab-120
scenes and on recorded real frames.
\begin{itemize}
  \item \textbf{Switching instructions mid-episode redirects the policy.} With the released
        DROID checkpoint on two-step tasks, we restored the scene when the first step
        finished and started a new session. Given the second step's instruction, the
        policy completed that step in 11 of 13 episodes; given the stale first
        instruction, in 0 of 13.
  \item \textbf{Online judging must be fast.} In a pilot, an LLM wrote a step plan. The
        policy reached the second step less often when the LLM also judged step completion
        online than when the simulator's checks switched the same plan (68\% vs
        87\%). The judge confirmed a finished step a median 4.1\,s
        after it finished. In the meantime the stale instruction led the policy to lift
        the placed object back out (15 of 57 episodes vs 1 of 52). The
        alternative, pausing the policy until the judge answers, would stall execution.
  \item \textbf{A visual plan works when it is named.} Painting the target object in a colour
        absent from the scene and naming that colour in the instruction (``put the pink
        object on the plate'') turns the policy's first move toward the painted object.
        Painting the target instead of a look-alike raised the probability of a first move
        toward the target by 0.80 [0.60, 0.97] on RoboLab frames with
        look-alike objects, and by 0.41 [0.20, 0.62] on recorded frames
        of a real FR3 (17 episodes). These are offline, one-chunk probes. On the
        real frames the paint did not beat the plain instruction on the first move, and it
        matched, but did not beat, naming the object's colour.
\end{itemize}

We are further researching the integration of \praxis{} into an agentic harness, in which a
language or vision-language agent drives \praxis{} as a tool. We expect this to address gaps
that \praxis{} currently has trouble with, such as long-horizon reasoning and memory.

\section*{Use of AI tools}
We used AI tools to help compile and write this report. The authors verified the accuracy of
its claims.

\end{document}